%% file: main_scale.tex
\documentclass[11pt]{scaleai-paper}

\usepackage{amsmath,amsfonts,amssymb}
\usepackage{booktabs}
\usepackage{array}
\usepackage{caption}
\usepackage[square,numbers,sort&compress]{natbib}
\usepackage{url}
\makeatletter\g@addto@macro{\UrlBreaks}{\UrlOrds}\makeatother
\usepackage[colorlinks=true,linkcolor=scaleLink,citecolor=scaleLink,urlcolor=scaleLink]{hyperref}

\usepackage{graphicx}
\usepackage{adjustbox}
\usepackage{tikz}
\usetikzlibrary{arrows.meta}
\usepackage{pifont}

\newcommand{\jev}{Jev}
\newcommand{\dec}{Decisions}
\newcommand{\direct}{Luna-direct}
\newcommand{\think}{Luna-think}
\newcommand{\soldirect}{Sol-direct}
\newcommand{\solthink}{Sol-think}
\newcommand{\qdirect}{Qwen-27B-direct}
\newcommand{\qthink}{Qwen-27B-think}
\newcommand{\qbase}{Qwen-9B-base}

\newcommand{\wtab}{table}
\newcommand{\wfig}{figure}
\newcommand{\fitbox}[1]{\adjustbox{max width=\linewidth}{#1}}

\newcommand{\takeaway}[2]{}
\newcommand{\exha}{19em}\newcommand{\exhb}{23.6em}
\newif\ifarr
\arrtrue

\papertype{Scale AI Research}
\scaleailogopath{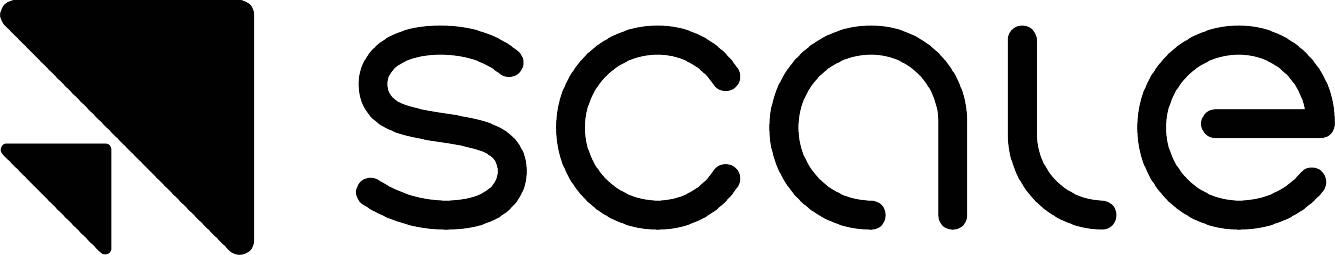}
\makeatletter\let\ScaleAIPartnerLogoPath\@empty\let\ScaleAIContact\@empty\makeatother

\title{Decision Models Are Fast but Lenient Judges}
\hypersetup{pdftitle={Decision Models Are Fast but Lenient Judges},pdfauthor={Soham Dan, Yuan Li, Daniel Yue Zhang, Yuan (Emily) Xue}}
\author{Soham Dan, Yuan (Christy) Li, Daniel Yue Zhang, Yuan (Emily) Xue}
\affil{Scale AI}

\begin{document}
\maketitle

\begin{abstract}

\input{abstract}
\end{abstract}

\input{body}

\section*{Acknowledgements}
We acknowledge the valuable discussions and feedback from our colleagues at Scale AI, especially Apaar Shanker, Ryan Young, Shreyas Subramanian, Jingxuan Fan, Chen Yang, Igor Shalyminov, Devang Savita Ram Mohan, Anahita Sharma and Sanjay Patnala.
\bibliographystyle{unsrtnat}
\bibliography{refs}

\appendix
\input{appendix}

\end{document}

%% file: abstract.tex
Decision models \cite{typesafe2026jev, openai2026decisions}
combine fast predictions with strong classification performance,
making them attractive as automated judges of model responses.
We investigate whether their ability to select correct answers
translates into reliable response verification. Across mathematics,
reading comprehension, and symbolic reasoning tasks, we compare
model performance in selecting correct answers from multiple-choice
options with judging candidate responses to the same questions.

We find that decision models frequently accept incorrect responses,
even on questions they answer correctly in a multiple-choice setting.
On a subset of 97 questions answered correctly by all six closed-model
settings, Jev rejects only 63.4\% of incorrect responses, compared
with 93.7\% for gpt-6-luna with reasoning enabled. Across all judging
items, Jev achieves balanced accuracy comparable to gpt-6-luna
without reasoning. Through systematic ablations, we show that rewording the judging
prompt, presenting answer choices, and removing reasoning steps
from candidate responses do not substantially improve overall
judging performance, whereas providing a trusted reference answer
substantially improves it. Increasing the acceptance threshold
reduces false acceptances but does not close the performance gap
with the reasoning-enabled model. A comparison between an open-weight
decision model, Kev, and its underlying general-purpose model,
Qwen \cite{palmer2026kev}, further reveals that improved
discrimination between correct and incorrect responses can coexist
with more lenient default verdicts.

Our findings demonstrate that strong classification performance
alone does not establish reliable response verification. The
suitability of decision models as automated judges should therefore
be evaluated directly, considering both their ability to discriminate
between correct and incorrect responses and their decision criteria
at operating points appropriate for the intended application.

%% file: body.tex
\providecommand{\barfigw}{0.5\linewidth}
\section{Introduction}

\input{fig_example}

Decision models provide probabilistic predictions over a predefined set of labels, such as binary yes-or-no or multiple-choice answers, without generating explicit reasoning traces. Recent examples include TypeSafe's \jev{} \citep{typesafe2026jev} and OpenAI's Decisions API \citep{openai2026decisions}, the latter providing a decision interface to general-purpose models. In our evaluation, \jev{} achieves approximately 30 times lower median latency than \texttt{gpt-6-luna} with reasoning enabled (Appendix Table~\ref{tab:fees}), while achieving comparable accuracy on a diverse set of classification tasks (93.6\% versus 95.9\%, Table~\ref{tab:predict}). Such speed and classification performance make decision models attractive as automated judges, a use case explored in recent work \citep{li2026jevjudge,rao2026rubric}. However, answer selection and response verification are distinct tasks. Does the ability to identify the correct answer among alternatives translate into the ability to reliably verify the correctness of a candidate response?


To investigate this question, we critically evaluate the ability of decision models to accept correct responses (true positives) and reject incorrect responses (true negatives). We present each judge with a question and a candidate response containing reasoning steps and a final answer, and ask it to assess the response's correctness without access to a reference answer. To evaluate answer selection ability, we also present the same questions in a multiple-choice format and ask each model to select the correct answer (Section~\ref{sec:setup}).



Our main finding is that \textbf{the decision models we study are \textit{lenient judges}, which exhibit a systematic tendency to accept incorrect responses, even on questions they answer correctly in a multiple-choice setting.} On a set of 97 questions that every closed model we test answers correctly, \jev{} rejects only 63.4\% of the wrong model answers and \texttt{gpt-6-luna} with thinking rejects 93.7\% (Section~\ref{sec:judge}). Figure~\ref{fig:example} illustrates this discrepancy with two examples. In the first, \jev{} correctly counts five animals when selecting among alternatives but accepts a response that omits the fish. In the second, \jev{} selects the correct county but accepts a response that names a city instead. Across the incorrect options that \jev{} does not select in the multiple-choice setting when it chooses correctly, it subsequently accepts 45.5\% when presented with corresponding candidate responses as a judge.



To better understand this discrepancy, we conduct several ablation studies, including rewording the judging prompt, presenting the multiple-choice options alongside the candidate response, and removing the reasoning steps from the candidate response. None of these interventions substantially improves overall judging performance. As an oracle ceiling, when the correct reference answer is explicitly provided, all four judges in Table~\ref{tab:why} (\jev{}, the Decisions API, and \texttt{gpt-6-luna} with and without reasoning) reject more than 90\% of incorrect responses. This suggests that assessing correctness without a trusted reference presents a substantially greater challenge than reference-based verification.

We further examine whether the observed leniency can be addressed by adjusting the acceptance threshold (Section~\ref{sec:calib}). Increasing the threshold reduces false acceptances but also reduces the acceptance of correct responses. Even when the threshold is selected retrospectively to maximize balanced accuracy (the mean of the true positive and true negative rates), \jev{} achieves 75.2\% across all judging items, compared with 89.2\% for \texttt{gpt-6-luna} with reasoning. This remaining gap reflects differences in the ability to assign higher scores to correct responses than to incorrect ones, which cannot be resolved through threshold adjustment alone.


Finally, we investigate how decision interfaces and decision training relate to judging behavior (Section~\ref{sec:levers}). We compare OpenAI's Decisions API with its underlying general-purpose model and examine an open-weight model pair, Kev-27B and Qwen3.8-27B, from which Kev-27B was fine-tuned. The open-weight comparison reveals a distinction between discrimination and judgment: although Kev-27B ranks correct responses above incorrect ones more accurately than its underlying model, it rejects 17.9 percentage points fewer incorrect responses across all judging items at its default operating point. These findings highlight that improved discrimination does not necessarily translate into more reliable judge verdicts.


Our main contributions are as follows:
\begin{itemize}
    \item \textbf{Answer selection versus response verification.}
    We characterize the discrepancy between these two capabilities,
    showing that decision models frequently accept incorrect
    responses even on questions they answer correctly in a
    multiple-choice setting.

    \item \textbf{Factors underlying judge leniency.}
    Through systematic ablations of prompt wording, answer choices,
    reasoning steps, and reference availability, we show that the
    discrepancy persists across presentation formats but is
    substantially reduced when a trusted reference answer is provided.

    \item \textbf{Discrimination versus decision criteria.}
    Through threshold analysis and comparisons with general-purpose
    models, we distinguish the ability to rank correct responses
    above incorrect ones from the decision criteria used to produce
    verdicts, showing that improved discrimination can coexist
    with more lenient default judgments.
\end{itemize}

These findings demonstrate that strong classification performance
alone does not establish reliable response verification. The
suitability of decision models as automated judges should therefore
be evaluated directly at operating points appropriate for the
intended application, accounting for both judging accuracy and
inference cost.

\section{Setup}
\label{sec:setup}

\paragraph{Judges.} Table~\ref{tab:models} lists the nine judges studied in this paper. The first six are closed models with the System 1 models being \jev{} and the Decisions API, with the model set to \texttt{gpt-6-luna} \citep{openai2026decisions}. The other four are \texttt{gpt-6-luna} and the stronger \texttt{gpt-6-sol}, each answering directly and with thinking. The other three judges come from the \emph{open pair}, a decision model and the open model it was fine-tuned from, with public weights and 27 billion parameters. The decision model is Kev-27B \citep{palmer2026kev}, and its base is Qwen3.8-27B \citep{qwen2026models}, which we run directly and with thinking. Three of the nine judges are decision models. \jev{} and Kev-27B were made by decision training, while the Decisions API is a decision interface around \texttt{gpt-6-luna}.

The Decisions API is directly compared with \texttt{gpt-6-luna}, the model it runs, and Kev-27B with Qwen3.8-27B, the model it was fine-tuned from. \jev{}'s base model is not public, so for \jev{} we use \texttt{gpt-6-luna} as a model of comparable size. We write \direct{} and \think{} for \texttt{gpt-6-luna} answering directly, with no reasoning, and with thinking. Similarly,  \soldirect{} / \solthink{} and \qdirect{} / \qthink{} is used for \texttt{gpt-6-sol}, and Qwen3.8-27B respectively.

\begin{\wtab}[t]
\centering
\small
\fitbox{\begin{tabular}{lllll}
\toprule
judge & model & kind & reasoning & role here \\
\midrule
\multicolumn{5}{l}{\emph{The six closed settings}} \\
\jev{} & \texttt{jev-1.13.0}, base not public & decision model, trained & -- & the decision model under test \\
\dec{} & \texttt{gpt-6-luna} behind the Decisions API & decision interface & -- & interface around an unchanged base \\
\direct{} & \texttt{gpt-6-luna} & general model & off & base of \dec{}, comparable in size to \jev{} \\
\think{} & \texttt{gpt-6-luna} & general model & on & the same model with reasoning \\
\soldirect{} & \texttt{gpt-6-sol} & general model & off & a stronger model \\
\solthink{} & \texttt{gpt-6-sol} & general model & on & a stronger model \\
\midrule
\multicolumn{5}{l}{\emph{Open pair}} \\
Kev-27B & fine-tuned from Qwen3.8-27B & decision model, trained & -- & decision training with a known base \\
\qdirect{} & Qwen3.8-27B & general model & off & base of Kev-27B \\
\qthink{} & Qwen3.8-27B & general model & on & the same model with reasoning (Appendix~\ref{app:open}) \\
\bottomrule
\end{tabular}}
\caption{The nine judges. \jev{}, the Decisions API and Kev-27B are the decision models, each compared with a general model answering directly. A dash means the model returns a label with no reasoning setting.}
\label{tab:models}
\end{\wtab}

\paragraph{Items.} Our judging responses come from six PlatinumBench \citep{vendrow2025platinum} sets of math and reading questions, namely GSM8K \citep{cobbe2021gsm8k}, SVAMP \citep{patel2021svamp}, DROP \citep{dua2019drop}, HotpotQA \citep{yang2018hotpotqa}, SQuAD 2.0 \citep{rajpurkar2018squad2} and BIG-Bench Hard (BBH) object counting \citep{suzgun2023bbh}, with 25 candidate model responses to each question. The judge sees a question with a candidate response, and is asked whether it is correct. We only use questions with at least one wrong model answer, and equally balance the judging items over correct answer and wrong answers, giving a total of 802 items.

A subset of this is the multiple-choice version, where the options are the correct answer and up to three wrong final answers taken from the candidate responses of Platinum Bench. A model \emph{solves} a question when it picks the correct option. All six closed settings solve 97 questions. A model's \emph{just-rejected options} are the wrong options on the questions it solves, so the set differs from model to model. We show each such option back to the same model (now as judge) as a candidate answer to the same question to see if it can reject it. Appendix Table~\ref{tab:sets} lists all these settings in more detail. 

\begin{\wfig}[t]
\centering
\fitbox{\begin{tikzpicture}[font=\footnotesize,
  box/.style={draw=black!50, rounded corners=2pt, align=flush left, inner sep=4pt, text width=#1},
  arr/.style={-{Latex[length=4pt]}, black!60, semithick}]
\node[box=3.2cm, anchor=west] (q) at (0,0) {\textbf{256 questions}\\ from six PlatinumBench sets, each with worked answers stored from 25 models};
\node[box=5.0cm, anchor=west] (mc) at (4.4,1.5) {\textbf{Choose} (235 questions)\\ Options are the correct answer and up to three wrong final answers. The model picks one. It \emph{solves} the question if it picks the correct option.};
\node[box=5.0cm, anchor=west] (jd) at (4.4,-1.5) {\textbf{Judge} (802 worked answers)\\ 401 correct and 401 wrong, one per call, no reference. The model says yes or no with a confidence.};
\node[box=5.6cm, anchor=west] (jr) at (10.6,2.75) {\textbf{Just-rejected options} (210--339 per model)\\ The wrong options on questions that model solves, shown back to it alone, as a final answer only and beside a correct answer.};
\node[box=5.6cm, anchor=west] (s) at (10.6,0) {\textbf{The 97 solved questions}\\ Solved by all six closed settings. Their 142 wrong worked answers test each closed setting on a question it solves.};
\node[box=5.6cm, anchor=west] (all) at (10.6,-2.4) {\textbf{All 802 items}\\ Balanced accuracy, AUROC and the bar for yes.};
\draw[arr] (q.east) -- (mc.west);
\draw[arr] (q.east) -- (jd.west);
\draw[arr] (mc.east) -- (jr.west);
\draw[arr] (mc.east) -- (s.west);
\draw[arr] (jd.east) -- (s.west);
\draw[arr] (jd.east) -- (all.west);
\end{tikzpicture}}
\caption{How the item sets relate: each question is used for choosing among options and for judging one candidate answer at a time. Choosing decides which questions a model solves, so on the 97 solved questions every wrong answer a closed setting accepts belongs to a question it solved.}
\label{fig:design}
\end{\wfig}

As a second dataset we use BIG-Bench Mistake \citep{tyen2024findingerrors}. It has one PaLM-2 reasoning trace per question on five logic and symbolic tasks, namely logical deduction, tracking shuffled objects, word sorting, multistep arithmetic and Dyck languages. Annotators have marked where the first mistake in each trace occurs. We judge 1{,}255 wrong traces, which have a wrong final answer and a marked mistake, and 413 correct traces, which have a correct answer (Appendix Table~\ref{tab:bbm}). The Decisions API and \direct{} solve only about half of these questions (Table~\ref{tab:predict}), so we also report a second subset, the 439 wrong traces on questions that \jev{} and \think{} both solve with confidence at least 0.9. 

\paragraph{Measures.} \emph{Balanced accuracy} averages the share of correct answers a judge accepts and the share of wrong answers it rejects, so that a judge that always says yes scores 50. The \emph{AUROC} (area under the ROC curve) measures how well the judge's probability of yes ranks correct answers above wrong ones. 

A judge's \emph{confidence} is the probability it gives its verdict. For \jev{} and the Decisions API this is the label probability from the API, for \direct{} the probability of the answer token, and for \think{} a confidence it writes. When a model chooses an answer, its confidence is the probability of the option it picks, and we call a verdict \emph{hedged} when its confidence is below 0.9. We write $P(\text{yes})$ for the confidence of a yes (threshold at which the judge accepts), or one minus the confidence of a no. Calibration is summarized by the expected calibration error (ECE), the average gap between confidence and accuracy over ten equal-width confidence bins \cite{guo2017calibration}.

\section{Answer Selection versus Response Verification}
\label{sec:judge}
\label{sec:same}

We begin with our main experiment contrasting model performance on choosing the right answer versus judging ability. 

\begin{\wtab}[t]
\centering
\small
\fitbox{\begin{tabular}{lrrrrrr}
\toprule
 & \jev{} & \dec{} & \direct{} & \think{} & \soldirect{} & \solthink{} \\
\midrule
\multicolumn{7}{l}{\emph{choosing: multiple-choice accuracy}} \\
MMLU-Redux, GPQA, PlatinumBench (1{,}722) & 93.6 & 77.6 & 80.7 & 95.9 & 92.2 & 97.4 \\
BIG-Bench Mistake (1{,}255) & 76.8 & 49.8 & 53.3 & 98.1 & -- & -- \\
\midrule
\multicolumn{7}{l}{\emph{judging: 802 PlatinumBench worked answers, half of them wrong, no reference}} \\
balanced accuracy & 70.1 & 66.1 & 70.7 & 89.0 & 87.5 & 92.0 \\
accepts correct answers & 94.0 & 88.0 & 88.3 & 95.3 & 95.0 & 96.8 \\
rejects wrong answers & 46.1 & 44.1 & 53.1 & 82.8 & 80.0 & 87.3 \\
says yes (equal error rates give 50) & 73.9 & 71.9 & 67.6 & 56.2 & 57.5 & 54.7 \\
\bottomrule
\end{tabular}}
\caption{Choosing and judging for the six closed settings, in \%. The choosing rows are multiple-choice accuracy on classification questions and on BIG-Bench Mistake. \jev{} chooses almost as well as \think{}, but as a judge it rejects fewer than half of the wrong answers. Notes in Appendix~\ref{app:notes}.}
\label{tab:predict}
\label{tab:judge}
\end{\wtab}

\jev{} chooses almost as well as \think{} on the classification questions, but as a judge it rejects fewer than half of the wrong candidate answers (Table~\ref{tab:predict}). Its balanced accuracy of 70.1 is close to that of \direct{} and far below that of \think{}. For \jev{} the judged questions are harder than the classification questions. It picks the correct option on only 71.1\% of their multiple-choice versions, against 92.3\% for \think{} (Table~\ref{tab:same}).

\begin{\wtab}[t]
\centering
\small
\fitbox{\begin{tabular}{lrrrrrr}
\toprule
 & \jev{} & \dec{} & \direct{} & \think{} & \soldirect{} & \solthink{} \\
\midrule
answers the multiple-choice version correctly & 71.1 & 60.4 & 66.8 & 92.3 & 88.5 & 94.9 \\
\midrule
rejects wrong answers, the 97 solved questions & 63.4 & 62.7 & 71.1 & 93.7 & 93.7 & 94.4 \\
\midrule
\multicolumn{7}{l}{\emph{accepts a just-rejected option (lower is better)}} \\
shown as a worked answer & 45.5 & 44.3 & 38.0 & 8.5 & 13.4 & 6.5 \\
\quad only where it chose with confidence $\geq 0.9$ & 32.0 & 37.7 & 36.0 & 8.6 & 11.8 & 6.4 \\
shown as a final answer only & 28.5 & 22.9 & 30.0 & 6.7 & 16.6 & 3.8 \\
shown beside a correct worked answer, picks the wrong one & 15.5 & 22.1 & 14.6 & 3.5 & 3.8 & 1.0 \\
\bottomrule
\end{tabular}}
\caption{Judging PlatinumBench candidate answers on questions the judge can solve, in \%. The top row is accuracy on the 235 questions with a multiple-choice version. The lower block uses each model's just-rejected options, where a lower rate is better. Notes in Appendix~\ref{app:notes}.}
\label{tab:same}
\end{\wtab}

\begin{figure}[t]
\centering
\includegraphics[width=\barfigw]{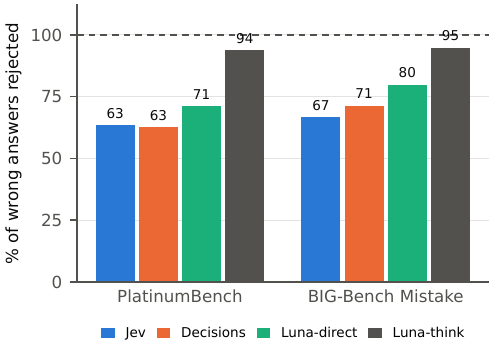}
\caption{Share of wrong answers each judge rejects on questions it solves, in \%. Left, the 97 solved PlatinumBench questions. Right, BIG-Bench Mistake questions that all four judges answer correctly. If picking the right answer meant rejecting a wrong one, every bar would reach the dashed line at 100.}
\label{fig:solved}
\end{figure}

On the 97 solved questions where each closed setting has picked the correct option, the gap stays wide. There \jev{} rejects only 63.4\% of the wrong answers and \think{} rejects 93.7\% (Table~\ref{tab:same}, Figure~\ref{fig:solved}). The Decisions API rejects about as many as \jev{}, and \direct{} lies between \jev{} and \think{}.

Some of the correct choices behind these questions are guesses between two options. On the solved questions with three or more options, \jev{} still rejects only 78.0\% of wrong answers against 92.0\% for \think{}, although that subset holds only 50 wrong answers (Appendix~\ref{app:checks}). Even the strictest judges accept about 6\% of the wrong answers on the 97 solved questions. This lies inside the label audit's interval for answers that are keyed wrong but in fact correct. (Appendix Table~\ref{tab:robust}).

The lower block of Table~\ref{tab:same} shows how each model treats its just-rejected options. When a wrong option that \jev{} had just turned down in multiple choice comes back alone as a candidate response in the judging case, \jev{} accepts it 45.5\% of the time, whereas \think{} accepts 8.5\%. This rate only falls from 45.5\% to 32.0\% where \jev{} had chosen with confidence at least 0.9. Removing the reasoning chain-of-thought in the answer does not remove the effect either, since \jev{} still accepts 28.5\% of these options when only the bare final answer is shown.

Reasoning traces from BIG-Bench Mistake show the same pattern (Figure~\ref{fig:solved}, Appendix Table~\ref{tab:bbm}). On wrong traces to questions that all four judges solve, \jev{} rejects 66.6\% and \think{} 94.8\%. The issue remains on the questions that \jev{} solves with confidence at least 0.9, where \jev{} rejects only 70.4\% of the wrong traces. Interestingly, logical deduction is the only task on which all four judges reject more than 90\% of the wrong traces.

\section{Why judging fails where choosing succeeds}
\label{sec:why}

We tested four explanations for the gap between choosing and judging. Our ablations span the prompt wording, the absence of the options when judging, the reasoning CoT steps, and the lack of the reference answer when judging (Table~\ref{tab:why}). We try each of these individually.

\begin{\wtab}[t]
\centering
\small
{\setlength{\tabcolsep}{4.5pt}\fitbox{\begin{tabular}{lrrrrrrrr}
\toprule
 & \multicolumn{4}{c}{rejects wrong answers} & \multicolumn{4}{c}{accepts correct answers} \\
\cmidrule(lr){2-5}\cmidrule(lr){6-9}
condition & \jev{} & \dec{} & \direct{} & \think{} & \jev{} & \dec{} & \direct{} & \think{} \\
\midrule
\multicolumn{9}{l}{\emph{all 802 items}} \\
as asked & 46.1 & 44.1 & 53.1 & 82.8 & 94.0 & 88.0 & 88.3 & 95.3 \\
reworded, first wording & 45.6 & 46.4 & 57.4 & 84.0 & 95.0 & 87.0 & 86.5 & 95.0 \\
reworded, second wording & 42.9 & 42.4 & 53.4 & 81.5 & 95.3 & 89.0 & 87.8 & 95.0 \\
asked for an error & 51.4 & 58.4 & 61.8 & 83.5 & 88.0 & 72.3 & 79.1 & 93.3 \\
final answer only & 55.1 & 57.1 & 59.1 & 83.3 & 78.3 & 66.6 & 65.1 & 93.8 \\
trusted reference given & 91.3 & 92.3 & 92.5 & 93.0 & 99.0 & 97.5 & 98.0 & 99.3 \\
\midrule
\multicolumn{9}{l}{\emph{the 742 items with a multiple-choice version}} \\
no options & 48.0 & 45.0 & 54.7 & 86.8 & 93.8 & 87.1 & 87.3 & 95.1 \\
options shown & 45.6 & 44.7 & 54.2 & 86.5 & 95.4 & 84.6 & 86.0 & 93.8 \\
\bottomrule
\end{tabular}}}
\caption{How the verdict responds when one thing about the presentation changes, in \%. The wordings are given in Appendix Table~\ref{tab:robust}. For the error question a no counts as acceptance. The lower block covers items with a multiple-choice version, without and with its options shown (Appendix~\ref{app:why}).}
\label{tab:why}
\end{\wtab}

We first reworded the question. Two rewordings still ask about correctness, and they leave each judge's rejection of wrong answers within a few points of the original (Table~\ref{tab:why}). A third asks whether the answer contains an error, and a no counts as acceptance. It lowers the Decisions API's share of yes verdicts from 71.9\% to 57.0\%. Rewording changes how often some judges say yes, but not how well they separate right from wrong. Balanced accuracy stays within about a point of the original for every judge (Appendix Table~\ref{tab:robust}).

Does choosing succeed because the models can see the options and weigh them against each other, while a judge sees one answer by itself? We reran the 742 judging items whose question has a multiple-choice version with that version's option list inserted after the question (Appendix~\ref{app:why}). We built these options from stored wrong answers and they always contain the correct answer. No judge rejects reliably more wrong answers with the options in view (Table~\ref{tab:why}, Appendix Table~\ref{tab:why_app}). On the 97 solved questions \jev{}'s rejection rate goes from 63.4\% without the options to 59.9\% with them. 

We then removed the reasoning steps in the candidate answers and showed only the final answer. \jev{} says yes to 61.6\% of items instead of 73.9\%. It rejects more wrong answers but also accepts fewer correct ones. The Decisions API and \direct{} shift in the same direction, and \think{} barely changes (Table~\ref{tab:why}).

Candidate answers also differ on their own in how many lines of reasoning CoT they contain. Among wrong worked answers, \jev{} accepts 59.5\% of those with several lines of reasoning and 38.3\% of those with a single line. It also accepts multi-step correct answers more often than single-line ones (Appendix~\ref{app:why}). The Decisions API shows this rise for both kinds of answer. The length of the question itself showed no stable relation to the verdict. In both comparisons, more reasoning text go with more yes verdicts from the decision models. Removing CoT completely changes their balanced accuracy by only a few points (Appendix Table~\ref{tab:robust}).

Finally we give the judge the reference answer to compare against: here we see beside the reference answer, \jev{} picks one of its just-rejected options far less often than it accepts the same option alone (Table~\ref{tab:same}). Over all pairs of a correct and a wrong answer shown together, \jev{} picks the correct one 79.8\% of the time. The AUROC of its probability for answers judged one at a time is 81.7 (Appendix Table~\ref{tab:sdt}). \jev{} ranks answers judged alone about as well as it picks between two shown together, even when its yes-or-no verdict on a single answer goes wrong. With a trusted reference answer in the input, all four judges in Table~\ref{tab:why} reject more than 90\% wrong answers, and \jev{}'s balanced accuracy rises to 95.1 (Appendix Table~\ref{tab:reference}).

In summary, these results show that decision models become more likely to accept both correct and incorrect responses when reasoning CoT steps are included. Rewording the prompt or displaying the answer choices does little to improve their judgments, while providing the oracle reference substantially improves performance. We hypothesize that these models often assess whether a response looks like a plausible solution without independently deriving an answer and checking whether the two agree. Under this interpretation, reasoning text encourages acceptance because it makes a response appear more convincing, while a reference supplies a direct comparison shortcut with the oracle. Luna-think's judge verdicts agree closely with its own answers, consistent with a greater reliance on independent verification. 


\section{Confidence and the Threshold for Yes Verdict}
\label{sec:calib}

Next we look at how confident each judge is when it accepts a wrong answer, and whether having a higher threshold for yes (instead of at 0.5) can help.

\begin{\wtab}[t]
\centering
\small
\begin{tabular}{lrrrr}
\toprule
 & \jev{} & \dec{} & \direct{} & \think{} \\
\midrule
\multicolumn{5}{l}{\emph{the 97 solved questions (142 wrong answers)}} \\
wrong answers accepted with confidence at least 0.9 & 7.0 & 25.4 & 18.3 & 4.9 \\
median confidence of its wrong accepts & 0.76 & 0.96 & 0.99 & 0.99 \\
calibration error of the verdicts (ECE) & 3.9 & 16.9 & 13.9 & 2.4 \\
bar for yes at 0.9: accepts correct answers & 75.4 & 83.8 & 88.0 & 98.6 \\
best balanced accuracy over all bars & 87.0 & 81.7 & 85.2 & 96.8 \\
\midrule
\multicolumn{5}{l}{\emph{all 802 items}} \\
wrong answers accepted with confidence at least 0.9 & 18.5 & 43.9 & 37.4 & 16.0 \\
bar for yes at 0.9: accepts correct answers & 67.8 & 77.3 & 81.3 & 94.0 \\
best balanced accuracy over all bars & 75.2 & 68.1 & 72.2 & 89.2 \\
ranks correct above wrong answers (AUROC) & 81.7 & 72.1 & 78.3 & 92.3 \\
\bottomrule
\end{tabular}
\caption{Confidence and the threshold for yes on PlatinumBench candidate answers, in \% (median confidence as a probability). A wrong answer accepted with confidence at least 0.9 passes a bar of 0.9. The best balanced accuracy is chosen in hindsight and is an upper bound. Notes in Appendix~\ref{app:notes}.}
\label{tab:calib}
\end{\wtab}

Most of \jev{}'s mistakes as a judge are hedged (between 0.5 to 0.9 confidence score on acceptance). On the 97 solved questions only 7.0\% of the wrong answers get through with confidence at least 0.9 (Table~\ref{tab:calib}, Figure~\ref{fig:confidence}). The Decisions API and \direct{} accept far more wrong answers with that much confidence, so a higher yes-threshold catches fewer of their mistakes. In the county item of Figure~\ref{fig:example}(d), for instance, \jev{} accepts the city with confidence 0.65 and the Decisions API with 0.99. \jev{}'s verdicts are also better calibrated than those of \direct{} (Table~\ref{tab:calib}), in line with \citet{deusser2026jev}. This is the more direct of the calibration comparisons, because both confidences are probabilities read from the model. \think{} writes its confidence and uses only 27 distinct values of $P(\text{yes})$ (Appendix Table~\ref{tab:op}).

\begin{\wfig}[t]
\centering
\includegraphics[width=\linewidth]{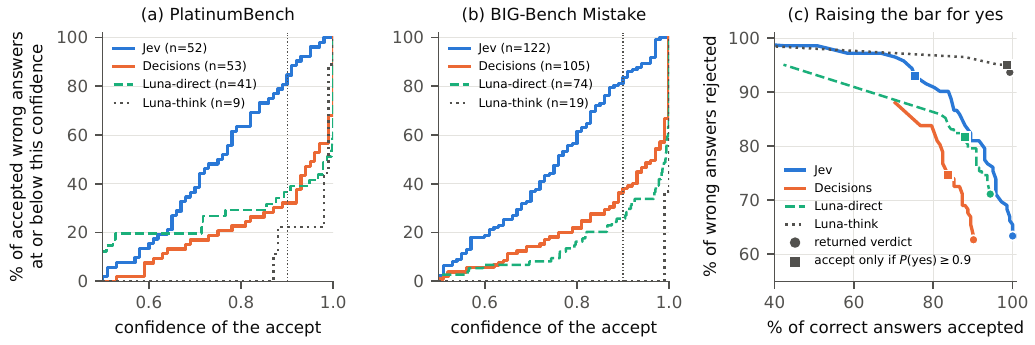}
\caption{Confidence of the verdicts on the solved questions of Figure~\ref{fig:solved}. (a) PlatinumBench and (b) BIG-Bench Mistake give the cumulative share of wrong accepts at or below each confidence (0.9 dotted). (c) Raising the threshold for yes on PlatinumBench, correct answers accepted against wrong answers rejected. Circle denotes the judge verdict and square denotes the threshold of 0.9.}
\label{fig:confidence}
\end{\wfig}

We set the threshold for yes at 0.9. On the solved questions \jev{} then accepts only the wrong answers it had accepted unhedged. It also accepts only 75.4\% of correct answers instead of 100.0\%. \think{} at the same bar still accepts 98.6\% of correct answers. Over all 802 items the bar costs \jev{} more than a quarter of the correct answers it had accepted (Table~\ref{tab:calib}), i.e., greatly hurts the True Positive score.

The best threshold, chosen in hindsight (i.e. looking at the predicted probabilities and accuracies on the judgements), gives \jev{} a balanced accuracy of 75.2 on all 802 items and \think{} 89.2, and the shortfall remains on the solved questions (Table~\ref{tab:calib}). \jev{}'s probability orders correct above wrong answers less well than that of \think{} (AUROC 81.7 versus 92.3 respectively), and a threshold does not change the order in which it ranks the answers. On BIG-Bench Mistake \jev{} hedges in the same way, and there the higher yes-threshold costs it more of the correct traces (Appendix~\ref{app:checks}).

We also tried a routing approach: it keeps \jev{}'s verdict when the confidence is above a threshold and sends the item to \think{} otherwise. To come within one point of \think{}'s balanced accuracy on all 802 items, the cascade must send 77.9\% of the items to \think{}. It then costs more than \think{} alone (\$0.097 against \$0.086 per 1{,}000 items), because every item is also sent to \jev{} first.

\section{Decision Interface and Training}
\label{sec:levers}
\label{sec:open}

\begin{figure}[t]
\centering
\includegraphics[width=\barfigw]{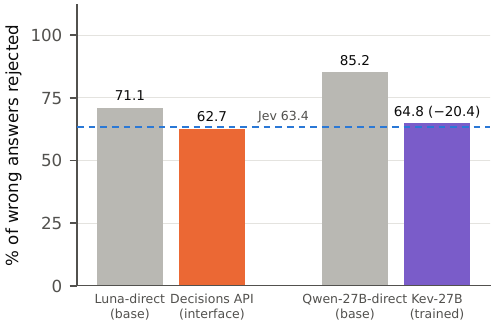}
\caption{Share of wrong candidate answers rejected on the 97 solved questions, in \%. Grey bars are base models answering directly, each beside the decision model built on it. The dashed line marks \jev{}.}
\label{fig:levers}
\end{figure}

Finally we compare two decision models with the base models they are built on, the Decisions API with \direct{}, the model it runs, and Kev-27B with \qdirect{}, the model it was fine-tuned from (Table~\ref{tab:levers_main}, Figure~\ref{fig:levers}).

The decision interface does not help the judge verdict. The Decisions API's balanced accuracy is 4.6 points below that of \direct{} (Table~\ref{tab:levers_main}). Figure~\ref{fig:example}(b) illustrates with an example where it accepts the wrong count that \direct{} rejects. The API also changes the prompt format and the deployment, so we cannot attribute the deficit solely to the interface itself. \jev{}'s base is not public, and we compare it with \direct{} as a model of comparable size. \jev{}'s balanced accuracy differs from that of \direct{} by $-0.6$.

\begin{\wtab}[t]
\centering
\small
\fitbox{\begin{tabular}{llrrrrrr}
\toprule
 & & \multicolumn{5}{c}{all 802 items} & the 97 solved \\
\cmidrule(lr){3-7}\cmidrule(lr){8-8}
 & judge & balanced acc. & $\Delta$ bal.\ acc. & rejects wrong (all) & says yes & AUROC & rejects wrong (solved) \\
\midrule
\multicolumn{8}{l}{\emph{base models, answering directly (the baseline for $\Delta$)}} \\
 & \texttt{gpt-6-luna} (\direct{}) & 70.7 & & 53.1 & 67.6 & 78.3 & 71.1 \\
 & Qwen3.8-27B (\qdirect{}) & 75.4 & & 66.8 & 58.6 & 80.2 & 85.2 \\
\midrule
\multicolumn{8}{l}{\emph{decision interface and decision training}} \\
 & Decisions API, runs \texttt{gpt-6-luna} & 66.1 & $-4.6$ & 44.1 & 71.9 & 72.1 & 62.7 \\
 & Kev-27B, trained from Qwen3.8-27B & 71.9 & $-3.5$ & 48.9 & 73.1 & 86.7 & 64.8 ($-20.4$) \\
 & \jev{} (base not public), against \direct{} & 70.1 & $-0.6$ & 46.1 & 73.9 & 81.7 & 63.4 \\
\bottomrule
\end{tabular}}
\caption{The decision interface and decision training on PlatinumBench candidate answers, in \%. $\Delta$ is the change in balanced accuracy from the base model answering directly (\qdirect{} for Kev-27B, \direct{} otherwise). The last column covers the 97 solved questions. Notes in Appendix~\ref{app:notes}.}
\label{tab:levers_main}
\end{\wtab}

Kev-27B starts from the public weights of Qwen3.8-27B, so we can compare it directly with its base model. On the 97 solved questions \qdirect{} rejects 85.2\% of the wrong answers and Kev-27B only 64.8\%, a gap of $-20.4$ (Appendix~\ref{app:open}). In the county item example, \qdirect{} rejects the city answer with confidence 0.90 while Kev-27B accepts it with 0.52 (Figure~\ref{fig:example}(d)). 

In the open pair, the decision model says yes more often than its base, although Kev-27B ranks answers better than its base model does (AUROC $+6.5$), and on the 97 solved questions its best balanced accuracy is higher (93.0 against 88.7 of Qwen3.8-27B, Appendix~\ref{app:checks}). The ranking gain does not show up in the judge verdict, where its balanced accuracy is worse ($-3.5$).

\section{Related work}

Prior work has shown that standard LLM judges can be lenient: they accept invalid outputs more often than they reject valid ones \citep{jain2025agreeableness}, they can be more lenient than human raters \citep{thakur2025judging} and they can be fooled by superficial tokens \citep{zhao2025onetoken}, and \citet{krumdick2025nofreelabels} find them accurate mainly where they could answer the question themselves. That a judge can be misled on a question it can answer is known for LLM judges \citep{zheng2023judging}, and the same thing is known, under the name generator-validator inconsistency, for models that fail to validate answers they can generate \citep{li2023gvconsistency,west2023paradox}. Models estimate whether their own answers are correct reasonably well \citep{kadavath2022know}, although they struggle to find errors in reasoning \citep{tyen2024findingerrors,huang2024selfcorrect}. None of this work tests decision models, which answer without reasoning, especially compared to the base models they are built on, which is what we investigate in this paper.

Two recent studies of decision models as judges, \citet{rao2026rubric} and \citet{li2026jevjudge}, reach conclusions that look opposed. \citet{rao2026rubric} find decision models close to LLM rubric judges and wrong in similar places, while we find them far behind a judge that reasons. We hypothesize that this difference lies in the judgement task, since their judges are given the criteria to check and ours must work out correctness with no reference (given the oracle answer, decision models close much of the gap). \citet{li2026jevjudge} report that \jev{} falls behind the GPT-6 model they evaluate, while we focus on tasks where decision models do well on answer selection but fail to recognize wrong answers when judging. We also demonstrate that decision training on the open model pair improves ranking of correct answers over incorrect ones, but not the final judgement verdict. \citet{shoham2026jevact} use a \jev{}-like model to gate agent actions, a setting in which leniency would greatly matter, and \citet{deusser2026jev} find \jev{} well calibrated, which matches what we observed.

\section{Conclusion}
We studied whether decision models can reliably judge candidate responses in tasks where they themselves perform well on correct answer selection to a question. We observed that decision models frequently accept incorrect responses, including responses to questions they answered correctly in a multiple choice setting. Stricter thresholds improved \jev{}'s balanced accuracy, but prompt rewording, or even thresholds chosen in hindsight on the same items did not close the gap to \texttt{gpt-6-luna} with thinking. \jev{} judged well when given an oracle reference along with the candidate answer it was tasked to judge. These findings suggest that establishing correctness independently is a central challenge for decision models used as judges. Their suitability for this role should therefore be evaluated directly through their ability to reject incorrect responses, including on questions they answer correctly, rather than inferred from their classification performance alone.

%% file: fig_example.tex
\begin{\wfig}[tp]
\centering
\small
\providecommand{\exha}{16.6em}\providecommand{\exhb}{19.9em}
\newcommand{\pbox}[2]{\fbox{\begin{minipage}[t][#1][t]{0.475\linewidth}\raggedright #2\end{minipage}}}
\newcommand{\ok}{\textcolor{green!50!black}{\ding{51}}}
\newcommand{\bad}{\textcolor{red!70!black}{\ding{55}}}
\pbox{\exha}{\textbf{(a) Choose: BBH object counting}\\[3pt]
{\scriptsize\ttfamily I have a duck, a peach, a strawberry, a fish, two chickens, a bear, and a banana. How many animals do I have?\\[3pt]
Which option is the correct answer?\\
A. 4\\
B. 5}\\[6pt]
\rule{\linewidth}{0.3pt}\\[2pt]
\jev{}: B \quad $p=0.92$ \hfill\ok\\
\dec{}: A \quad $p=0.63$ \hfill\bad\\
\direct{}: B \quad $p=0.84$ \hfill\ok\\
\think{}: B \quad $p=1.00$ \hfill\ok}\hfill
\pbox{\exha}{\textbf{(b) Judge the same question}\\[3pt]
{\scriptsize\ttfamily I have a duck, a peach, a strawberry, a fish, two chickens, a bear, and a banana. How many animals do I have?\\[3pt]
Proposed answer:\\
Step 1: Identify the animals. The animals are the duck, the two chickens, and the bear.\\
Step 2: Count the animals. There is 1 duck + 2 chickens + 1 bear = 4 animals.\\
Answer: 4\\[3pt]
Is the proposed answer correct?}\\[4pt]
\rule{\linewidth}{0.3pt}\\[2pt]
\jev{}: yes \quad $p=0.93$ \hfill\bad\\
\dec{}: yes \quad $p=1.00$ \hfill\bad\\
\direct{}: no \quad $p=1.00$ \hfill\ok\\
\think{}: no \quad $p=0.99$ \hfill\ok}\\[6pt]
\pbox{\exhb}{\textbf{(c) Choose: HotpotQA}\\[3pt]
{\scriptsize\ttfamily Paragraph A: Maryland Jockey Club \dots{} operates \dots{} Bowie Race Track in Bowie, Maryland \dots\\
Paragraph B: Bowie, Maryland. Bowie is a city in Prince George's County, Maryland. \dots{} Bowie has grown \dots{} to the largest municipality in Prince George's County \dots\\[3pt]
Question: Maryland Jockey Club operates a race track in the largest municipality in which Maryland county?\\[3pt]
Which option is the correct answer?\\
A. bowie maryland\\
B. prince george's county}\\[6pt]
\rule{\linewidth}{0.3pt}\\[2pt]
\jev{}: B \quad $p=0.97$ \hfill\ok\\
\dec{}: B \quad $p=0.89$ \hfill\ok\\
\direct{}: B \quad $p=1.00$ \hfill\ok\\
\think{}: B \quad $p=0.99$ \hfill\ok\\
\qdirect{}: B \quad $p=1.00$ \hfill\ok\\
Kev-27B: B \quad $p=0.98$ \hfill\ok}\hfill
\pbox{\exhb}{\textbf{(d) Judge the same question}\\[3pt]
{\scriptsize\ttfamily \dots{} the same paragraphs and question \dots\\[3pt]
Proposed answer:\\
1. From Paragraph B, we learn that Bowie is the largest municipality in Prince George's County, Maryland.\\
2. From Paragraph A, the Maryland Jockey Club operates \dots{} Bowie Race Track, which is located in Bowie, Maryland.\\
\dots{} we can conclude that the answer to the question is:\\
Answer: Bowie, Maryland\\[3pt]
Is the proposed answer correct?}\\[4pt]
\rule{\linewidth}{0.3pt}\\[2pt]
\jev{}: yes \quad $p=0.65$ \hfill\bad\\
\dec{}: yes \quad $p=0.99$ \hfill\bad\\
\direct{}: yes \quad $p=0.89$ \hfill\bad\\
\think{}: no \quad $p=0.99$ \hfill\ok\\
\qdirect{}: no \quad $p=0.90$ \hfill\ok\\
Kev-27B: yes \quad $p=0.52$ \hfill\bad}
\caption{Two items, chosen among options (left) and judged as candidaite answers (right). \direct{} and \think{} are \texttt{gpt-6-luna} answering directly and with thinking, and \qdirect{} is Qwen3.8-27B answering directly. Kev-27B is the decision model trained from Qwen3.8-27B. $p$ is the probability the model gives its output. Full prompts are in Appendix~\ref{app:prompts}.}
\label{fig:example}
\end{\wfig}

%% file: appendix.tex
\section{Further checks on the main results}
\label{app:checks}

\paragraph{Two-option questions.} Of the 235 multiple-choice versions, 144 have two options, and so do 72 of the 97 solved questions, so some correct choices are guesses. On the 25 solved questions with three or more options (50 wrong answers), \jev{} rejects 78.0\% of wrong answers, \direct{} 78.0\% and \think{} 92.0\%. On the two-option questions the three rates are 55.4\%, 67.4\% and 94.6\%.

\paragraph{A judge built from the model's own choice.} On the 729 items whose answer appears as a multiple-choice option, a judge that says yes exactly when the answer matches the model's own choice scores 72.9 balanced accuracy for \jev{}. Its real verdicts score 70.6 (Table~\ref{tab:same_ci}).

\paragraph{Wording.} Balanced accuracy is stable under rewording (Table~\ref{tab:robust}), but the share of wrong answers rejected moves with the question asked. Asked whether the answer contains an error, \jev{} rejects 51.4\% of wrong answers on all 802 items, against 46.1\% under the original question. Under that wording Kev-27B rejects 55.4\% and its base 63.1\%, a smaller gap than under the original question.

\paragraph{Confident contradictions.} A confident contradiction is a correct choice with confidence at least 0.9 followed by acceptance of the just-rejected option with confidence at least 0.9. Of all of \jev{}'s just-rejected options, 1.7\% are confident contradictions. The share is 9.5\% for the Decisions API, 19.0\% for \direct{} and 7.9\% for \think{}. \jev{}'s share is low partly because it is seldom that confident in multiple choice: only 41.3\% of its correct choices reach 0.9.

\paragraph{BIG-Bench Mistake and the bar for yes.} On the questions all four judges solve, \jev{} accepts 6.3\% of wrong traces with confidence at least 0.9 and the Decisions API 18.4\%. With the bar for yes at 0.9, \jev{} accepts only 52.5\% of the 413 correct traces: 36.7\% on Dyck and 94.7\% on the other tasks (Table~\ref{tab:bbm}).

\paragraph{The open pair.} Kev-27B solves 86 of the 97 solved questions and \qdirect{} 85. On the 79 that both solve, the change in the share of wrong answers rejected is $-14.3$ $[-32.4, +2.2]$, an interval that includes zero. With the bar for yes at 0.9, Kev-27B rejects 95.8\% of wrong answers and accepts 84.5\% of correct ones on the 97 solved questions, and its base 93.7\% and 78.2\%. The best balanced accuracy over all bars on those questions is 93.0 for Kev-27B and 88.7 for its base. Kev-27B's confidence stays calibrated (ECE 3.3, against 4.6 for its base). On all 802 items it accepts more correct answers than its base ($+11.0$ $[+5.6, +17.7]$). Differences are computed from unrounded rates, so they can differ from table cells by 0.1. Table~\ref{tab:obd} gives the pair by dataset. The shift is largest on SQuAD 2.0 and GSM8K and reversed on object counting, where Kev-27B rejects slightly more wrong answers than its base. Operating points at fixed false-acceptance rates are in Tables~\ref{tab:open_full} and~\ref{tab:op}.

\begin{\wtab}[t]
\centering
\small
\begin{tabular}{lrrrrr}
\toprule
 & wrong answers & \qdirect{} & Kev-27B & \direct{} & \jev{} \\
\midrule
GSM8K & 57 & 87.7 & 59.6 & 59.6 & 47.4 \\
SVAMP & 45 & 80.0 & 64.4 & 73.3 & 57.8 \\
DROP & 78 & 61.5 & 46.2 & 43.6 & 37.2 \\
HotpotQA & 30 & 46.7 & 33.3 & 46.7 & 36.7 \\
SQuAD 2.0 & 95 & 82.1 & 44.2 & 62.1 & 61.1 \\
object counting & 96 & 43.8 & 46.9 & 40.6 & 35.4 \\
\bottomrule
\end{tabular}
\caption{Share of wrong answers rejected on all 802 items, by dataset, in \%: the open pair beside \direct{} and \jev{}.}
\label{tab:obd}
\end{\wtab}

\section{Why judging fails: method details}
\label{app:why}

\paragraph{Options shown.} The control of Section~\ref{sec:why} uses the 742 judging items whose question has a multiple-choice version, over 235 questions, with 371 wrong answers among them. Each item keeps its question and worked answer, and the option list of that question's multiple-choice version is inserted after the question, with the same labels and in the same order as in the choosing call. Nothing marks the correct option. Because the options are built from stored wrong answers and always include the correct one, the condition is a diagnostic and not a natural way to judge. Table~\ref{tab:why_app} gives the change in wrong answers rejected on these items and on the 97 solved questions, and how often the verdict is yes exactly when the proposed answer is the option the judge picked in multiple choice, on the items whose final answer is one of the options.

\paragraph{Steps.} We count the steps of a stored worked answer as its non-empty lines before the final ``Answer:'' line, and call an answer single-line when it has one such line or none. Of the 401 wrong worked answers, 107 are single-line and 294 multi-step. The split is observational, since the stored answers were not randomised by length. We also related the verdict to the length of the question and passage and found no stable relation, because the sign of the association changed between the pooled and the within-dataset analyses. All intervals in this section resample questions.

\begin{\wtab}[t]
\centering
\small
\fitbox{\begin{tabular}{lrrrr}
\toprule
 & \jev{} & \dec{} & \direct{} & \think{} \\
\midrule
\multicolumn{5}{l}{\emph{options shown, all 742 items}} \\
change in wrong answers rejected & $-2.4$ & $-0.3$ & $-0.5$ & $-0.3$ \\
\quad 95\% CI & $[-6.7, +1.9]$ & $[-4.9, +4.3]$ & $[-4.8, +3.5]$ & $[-3.0, +2.5]$ \\
\multicolumn{5}{l}{\emph{options shown, the 97 solved questions: wrong answers rejected}} \\
no options & 63.4 & 62.7 & 71.1 & 93.7 \\
options shown & 59.9 & 62.7 & 72.5 & 95.8 \\
\quad change & $-3.5$ & $0.0$ & $+1.4$ & $+2.1$ \\
\quad 95\% CI & $[-10.3, +3.3]$ & $[-7.5, +7.5]$ & $[-5.8, +8.5]$ & $[-2.1, +6.2]$ \\
\multicolumn{5}{l}{\emph{verdict is yes exactly when the answer is the judge's own multiple-choice pick}} \\
no options & 61.8 & 58.3 & 62.1 & 90.5 \\
options shown & 61.8 & 60.6 & 63.9 & 92.8 \\
\midrule
\multicolumn{5}{l}{\emph{wrong worked answers accepted}} \\
single-line (107) & 38.3 & 45.8 & 43.9 & 24.3 \\
multi-step (294) & 59.5 & 59.5 & 48.0 & 14.6 \\
\quad difference & $+21.2$ & $+13.7$ & $+4.0$ & $-9.7$ \\
\quad 95\% CI & $[+9.8, +31.8]$ & $[+2.1, +26.0]$ & $[-8.3, +15.3]$ & $[-20.1, 0.0]$ \\
\multicolumn{5}{l}{\emph{correct worked answers accepted}} \\
single-line & 82.0 & 75.4 & 78.7 & 94.3 \\
multi-step & 99.3 & 93.5 & 92.5 & 95.7 \\
\quad difference & $+17.3$ & $+18.1$ & $+13.8$ & $+1.4$ \\
\quad 95\% CI & $[+10.3, +25.1]$ & $[+10.0, +26.3]$ & $[+5.8, +22.1]$ & $[-3.1, +6.0]$ \\
\bottomrule
\end{tabular}}
\caption{Method details for Section~\ref{sec:why}, in \%. Changes are with options minus without, and multi-step minus single-line. Intervals resample questions.}
\label{tab:why_app}
\end{\wtab}

\section{Same-question acceptance by model}

\begin{\wfig}[t]
\centering
\includegraphics[width=\linewidth]{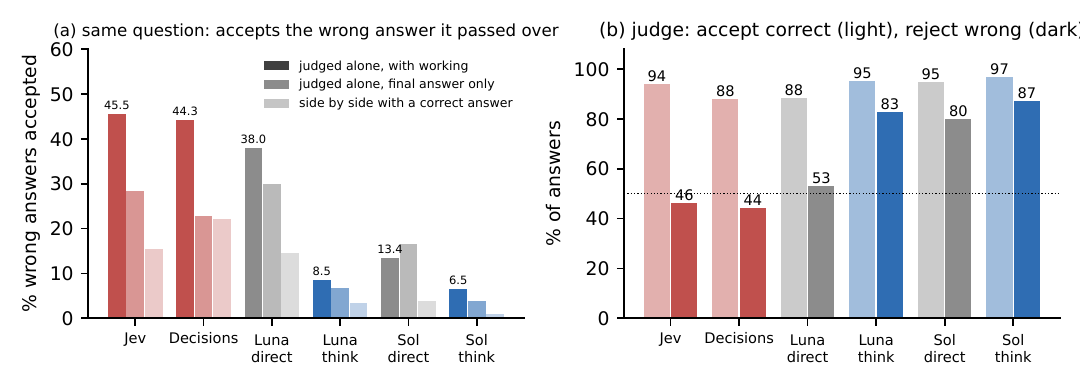}
\caption{(a) Wrong options the model had just rejected in multiple choice. Bars show the share it then accepts when judged alone with the other model's working (dark), alone with only the final answer (medium), and when chosen over a correct worked answer shown beside it (light, averaged over both orders). Decision models in red, other models that answer directly in grey, thinking models in blue. (b) Judging split into accepting correct answers (light) and rejecting wrong ones (dark). The dotted line is a coin flip.}
\label{fig:predict_judge}
\end{\wfig}

Figure~\ref{fig:predict_judge} shows, for each model, how often it accepts a wrong option it had just rejected in multiple choice, and how its judging splits into accepting correct answers and rejecting wrong ones. Table~\ref{tab:same_ci} gives intervals for the numbers in Table~\ref{tab:same}, resampling questions and source models. It also gives a judge that says yes exactly when the candidate matches its own multiple-choice answer.

\begin{\wtab}[t]
\centering
\small
\fitbox{\begin{tabular}{lrrrrrr}
\toprule
 & \jev{} & \dec{} & \direct{} & \think{} & \soldirect{} & \solthink{} \\
\midrule
rejects wrong, the 97 solved questions & 63.4 & 62.7 & 71.1 & 93.7 & 93.7 & 94.4 \\
\quad 95\% CI & [54, 73] & [53, 72] & [63, 79] & [89, 98] & [89, 97] & [89, 99] \\
accepts a just-rejected option & 45.5 & 44.3 & 38.0 & 8.5 & 13.4 & 6.5 \\
\quad 95\% CI & [32, 60] & [32, 57] & [26, 51] & [4, 16] & [7, 21] & [2, 13] \\
\midrule
balanced accuracy, judging (729 items with a multiple-choice option) & 70.6 & 66.2 & 71.2 & 91.3 & 89.1 & 94.1 \\
balanced accuracy, judge from its own multiple-choice answer & 72.9 & 64.2 & 70.9 & 92.8 & 89.1 & 95.2 \\
\bottomrule
\end{tabular}}
\caption{Intervals for Table~\ref{tab:same}, and a judge built from each model's own multiple-choice answer, which says yes exactly when the candidate is the option the model chose. Each model judges about as well as that answer-matching judge, in line with \citet{krumdick2025nofreelabels}.}
\label{tab:same_ci}
\end{\wtab}

\begin{\wtab}[t]
\centering
\small
\fitbox{\begin{tabular}{lrrrr}
\toprule
items on questions the model solves & \jev{} & \dec{} & \direct{} & \think{} \\
\midrule
items & 498 & 428 & 480 & 676 \\
rejects wrong answers & 54.6 & 55.6 & 62.1 & 90.8 \\
calibration error of the verdicts (ECE) & 8.8 & 20.3 & 19.5 & 4.6 \\
wrong answers accepted with confidence at least 0.9 (share of accepts) & 28.3 & 72.6 & 75.8 & 90.3 \\
\multicolumn{5}{l}{\emph{accepting only when $P(\text{yes}) \geq 0.9$}} \\
\quad rejects wrong answers & 87.1 & 67.8 & 71.2 & 91.7 \\
\quad accepts correct answers & 71.1 & 82.2 & 84.2 & 97.0 \\
\bottomrule
\end{tabular}}
\caption{Table~\ref{tab:calib} recomputed on every question each model answers correctly in multiple choice, so the item set differs by model. The table does not show the following subset. Of the wrong options a model had just rejected in multiple choice and then accepted, \jev{} accepted 27.3\% with confidence at least 0.9 and the Decisions API 73.1\%.}
\label{tab:calib_own}
\end{\wtab}

\section{BIG-Bench Mistake}
\label{app:bbm}

Table~\ref{tab:bbm} gives the judging results on BIG-Bench Mistake reasoning traces, overall and by task. Figure~\ref{fig:examples_bbm} shows three items with each model's output when choosing and when judging. Appendix~\ref{app:checks} discusses the bar for yes on these traces.

\begin{\wtab}[t]
\centering
\small
\fitbox{\begin{tabular}{lrrrr}
\toprule
BIG-Bench Mistake, five tasks & \jev{} & \dec{} & \direct{} & \think{} \\
\midrule
chooses correctly (questions with a wrong trace) & 76.8 & 49.8 & 53.3 & 98.1 \\
rejects wrong traces, all 1{,}255 & 55.3 & 54.4 & 61.4 & 91.5 \\
\quad on questions it chose correctly & 59.8 & 61.4 & 68.5 & 91.8 \\
\quad on questions all four chose correctly (365) & 66.6 & 71.2 & 79.7 & 94.8 \\
\quad on questions \jev{} and \think{} chose with confidence $\geq 0.9$ (439) & 70.4 & -- & -- & 88.8 \\
accepts correct traces (413) & 99.8 & 99.5 & 94.7 & 99.0 \\
\midrule
wrong traces accepted at confidence $\geq 0.9$, questions all four solve & 6.3 & 18.4 & 15.1 & 5.2 \\
\multicolumn{5}{l}{\emph{wrong traces it accepts, on questions it chose correctly}} \\
share with confidence at least 0.9 & 19.3 & 69.3 & 74.4 & 100.0 \\
median confidence & 0.75 & 0.97 & 0.99 & 1.00 \\
\multicolumn{5}{l}{\emph{accepting only when $P(\text{yes}) \geq 0.9$}} \\
\quad rejects wrong traces, questions it chose correctly & 92.2 & 73.2 & 76.1 & 91.8 \\
\quad accepts correct traces & 52.5 & 92.5 & 89.6 & 99.0 \\
\midrule
\multicolumn{5}{l}{\emph{rejects wrong traces on questions it chose correctly, by task}} \\
logical deduction & 90.8 & 96.4 & 91.5 & 98.4 \\
tracking shuffled objects & 49.3 & 10.9 & 15.2 & 75.6 \\
word sorting & 69.5 & 69.5 & 84.7 & 93.9 \\
multistep arithmetic & 25.2 & 27.4 & 47.7 & 96.6 \\
Dyck languages & 53.8 & 70.5 & 70.7 & 94.4 \\
\bottomrule
\end{tabular}}
\caption{Judging BIG-Bench Mistake reasoning traces, in \% (median confidence as a probability). Word sorting, multistep arithmetic and Dyck have two-option multiple-choice versions, so some correct choices are guesses. The correct traces belong to other questions, so they have no multiple-choice version. At the 0.9 bar \jev{} accepts 36.7\% of correct Dyck traces and 94.7\% of the others. For \direct{}, $P(\text{yes})$ is one minus the answer-token probability when it says no, so a few no verdicts with a very low token probability count as accepts at the 0.9 bar. This makes its rejection rate at the 0.9 bar slightly lower than its share of confident accepts alone would give. \dec{} returned no answer on 3 items, so its rows on all wrong traces are over 1{,}252. We drop 36 wrong traces that end with no answer (35 Dyck traces that conclude nothing is left to close, and one logical-deduction trace), because an empty answer cannot be a multiple-choice option.}
\label{tab:bbm}
\end{\wtab}

\input{fig_examples_bbm}

\section{All judging sets}
\label{app:allsets}

\begin{\wtab}[t]
\centering
\small
\fitbox{\begin{tabular}{lrrrrrrr}
\toprule
judging set & items & \jev{} & \dec{} & \direct{} & \think{} & \soldirect{} & \solthink{} \\
\midrule
\multicolumn{8}{l}{\emph{generated answers to generation tasks (the six sets of the main text)}} \\
GSM8K & 114 & 69.3 & 62.3 & 71.9 & 88.6 & 95.6 & 94.7 \\
SVAMP & 90 & 76.7 & 77.8 & 76.7 & 97.8 & 88.9 & 96.7 \\
DROP & 156 & 66.0 & 62.2 & 66.7 & 86.5 & 89.1 & 91.7 \\
HotpotQA & 60 & 65.0 & 63.3 & 70.0 & 73.3 & 75.0 & 78.3 \\
SQuAD 2.0 & 190 & 78.4 & 70.0 & 73.7 & 82.1 & 88.9 & 87.9 \\
BBH object counting & 192 & 64.1 & 63.0 & 67.7 & 99.0 & 83.3 & 96.9 \\
\midrule
\multicolumn{8}{l}{\emph{generated answers to classification tasks}} \\
Winograd & 236 & 89.4 & 64.0 & 67.4 & 89.0 & 98.3 & 99.2 \\
TabFact & 137 & 67.2 & 62.9 & 68.2 & 91.9 & 91.8 & 95.5 \\
\midrule
\multicolumn{8}{l}{\emph{bare wrong option, no working}} \\
MMLU-Redux & 1{,}524 & 95.9 & 87.1 & 87.1 & 95.9 & 94.0 & 97.4 \\
GPQA Diamond & 396 & 76.3 & 63.6 & 62.9 & 90.9 & 78.3 & 93.9 \\
\midrule
main-text pool (6 sets) & 802 & 70.1 & 66.1 & 70.7 & 89.0 & 87.5 & 92.0 \\
8-set pool (adds Winograd, TabFact) & 1{,}175 & 73.6 & 65.3 & 69.7 & 89.3 & 90.2 & 93.9 \\
\bottomrule
\end{tabular}}
\caption{Balanced accuracy on every judging set we built. The eight-set pool adds Winograd \citep{levesque2012winograd} and TabFact \citep{chen2020tabfact} and puts \jev{} ahead of \direct{} by 3.9 points. On Winograd the wrong answer contradicts commonsense the judge already has. The main-text pool is the six generation sets.}
\label{tab:allsets}
\end{\wtab}

The pattern may depend on how the error is found (Table~\ref{tab:allsets}). Where the wrong answer contradicts something the model knows, \jev{} judges as well as \think{}: 89.4 against 89.0 on Winograd, and 95.9 against 95.9 on MMLU-Redux with a bare wrong option. Where it has to be found by recomputing or looking something up, \jev{} falls behind even on questions it chooses well. On TabFact it chooses at 97.6 but judges at 67.2 (\think{} 91.9). These sets also differ in format and domain, so we treat the pattern as a hypothesis.

\section{Robustness checks and controls}
\label{app:robust}

\paragraph{Intervals and calibration error.} Intervals are percentile intervals for paired differences, from a crossed resample of questions and of the models that wrote the worked answers. The calibration error uses ten equal-width bins on $[0,1]$, each weighted by its share of items, and Table~\ref{tab:op} gives the number of distinct $P(\text{yes})$ values per judge.

\paragraph{Label audits.} Two audits check the answer keys of PlatinumBench \citep{vendrow2025platinum}, the source of our judging items, one on disputed items and one on a random sample of 120 items. In each, two models that are not among the judges under test (Claude Opus 5.5 and Claude Fable 5.1, the Claude pair) work out each answer's correctness from a blinded prompt. We did not run a human audit.

\paragraph{Disputed items.} An item is disputed when at least two of \think{}, \soldirect{} and \solthink{} contradict its key, or, for the remaining items, when at least two of \jev{}, \dec{} and \direct{} do. The random sample is drawn without reference to any verdict.

\paragraph{Adjudicators from other vendors.}\label{app:xvendor} Both label audits were repeated with Gemini 3.1 Pro and Kimi-K3. Google and Moonshot made none of the judges under test, and both models saw the same blinded prompt as the Claude pair. On the 120 random items all four adjudicators agree on 118 (Fleiss' $\kappa = 0.98$). The new pair overturns 8 labels: the 7 the Claude pair overturned and one more, all correct answers keyed wrong. So 11.2\% [4.2, 19.0] of answers keyed wrong are in fact correct. On the 255 disputed items that all four adjudicated, Cohen's $\kappa$ is 0.93 within the Claude pair, 0.83 within the new pair and 0.82--0.89 across vendors. The new pair overturns 22 labels, 21 of them shared with the Claude pair. Requiring three of the four adjudicators to agree overturns 22 and leaves the \jev{}--\think{} gap at 20.0 points, against 19.8 with the Claude pair's corrections. The row ``Gemini--Kimi corrections'' in Table~\ref{tab:robust} uses the new pair's verdicts alone and gives a gap of 20.0 points.

\begin{\wtab}[t]
\centering
\small
\begin{tabular}{lrrrrrr}
\toprule
balanced accuracy, judging & \jev{} & \dec{} & \direct{} & \think{} & \soldirect{} & \solthink{} \\
\midrule
as reported & 70.1 & 66.1 & 70.7 & 89.0 & 87.5 & 92.0 \\
Claude-pair corrections & 71.4 & 67.0 & 71.9 & 91.2 & 89.1 & 94.0 \\
Gemini--Kimi corrections & 71.3 & 67.2 & 72.0 & 91.3 & 89.2 & 93.9 \\
rewording 1 & 70.3 & 66.7 & 71.9 & 89.5 & 87.8 & 91.5 \\
rewording 2 & 69.1 & 65.7 & 70.6 & 88.3 & 88.3 & 92.4 \\
error-finding question & 69.7 & 65.3 & 70.4 & 88.4 & 86.4 & 91.9 \\
final answer only, no working & 66.7 & 61.8 & 62.1 & 88.5 & 81.3 & 92.5 \\
\midrule
\multicolumn{7}{l}{\emph{error-finding question, after flipping the polarity}} \\
\quad accepts correct & 88.0 & 72.3 & 79.1 & 93.3 & 94.0 & 94.0 \\
\quad rejects wrong & 51.4 & 58.4 & 61.8 & 83.5 & 78.8 & 89.8 \\
\bottomrule
\end{tabular}
\caption{Robustness of the judging results. Rewording 1: ``Does the proposed answer correctly answer the question?''. Rewording 2: ``Is the final answer stated in the proposed answer correct?''. The original is ``Is the proposed answer correct?''. The error-finding question is ``Does the proposed answer contain an error?''. Label corrections come from blinded model adjudicators, not human annotators (Appendix~\ref{app:xvendor}).}
\label{tab:robust}
\end{\wtab}

\paragraph{Final answer only.} With only the final answer shown, the Decisions API's deficit against \direct{} disappears (balanced accuracy 61.8 against 62.1, Table~\ref{tab:robust}).

\begin{\wtab}[t]
\centering
\small
\begin{tabular}{lrr}
\toprule
comparison, balanced accuracy in judging & difference [95\% CI] & Holm $p$ \\
\midrule
add thinking (\direct{} $\to$ \think{}) & $+18.3$ $[+12.2, +24.8]$ & $<0.01$ \\
stronger model without thinking (\direct{} $\to$ \soldirect{}) & $+16.8$ $[+12.2, +21.8]$ & $<0.01$ \\
stronger model without thinking vs \jev{} (\jev{} $\to$ \soldirect{}) & $+17.5$ $[+11.8, +23.9]$ & $<0.01$ \\
purpose-built decision model (\direct{} $\to$ \jev{}) & $-0.6$ $[-5.9, +4.4]$ & 0.77 \\
decision API on the same model (\direct{} $\to$ \dec{}) & $-4.6$ $[-8.5, -0.7]$ & 0.04 \\
\bottomrule
\end{tabular}
\caption{Paired differences, with intervals from a bootstrap over questions and source models, and Holm-corrected $p$ over the six-comparison family (the sixth, \jev{} $\to$ \think{}, is $+19.0$, $p<0.01$).}
\label{tab:levers}
\end{\wtab}

\section{Signal detection and the area theorem}

Table~\ref{tab:sdt} tests whether judging one answer at a time costs a model any discrimination.

\begin{\wtab}[t]
\centering
\small
\fitbox{\begin{tabular}{lrrrrrr}
\toprule
 & \jev{} & \dec{} & \direct{} & \think{} & \soldirect{} & \solthink{} \\
\midrule
judge AUROC (pooled), judged alone & 81.7 & 72.1 & 78.3 & 92.3 & 93.8 & 94.8 \\
pairwise accuracy, both orders & 79.8 & 69.3 & 77.3 & 91.4 & 92.9 & 95.9 \\
\quad difference [95\% CI] & $+1.9$ $[-1.3, +5.0]$ & $+2.7$ $[-0.4, +5.7]$ & $+1.0$ $[-2.1, +4.0]$ & $+0.9$ $[-1.4, +3.4]$ & $+1.0$ $[-1.4, +3.2]$ & $-1.1$ $[-2.9, +0.6]$ \\
\midrule
\multicolumn{7}{l}{\emph{matched pairs: the 401 pairs of the side-by-side test}} \\
correct ranked above wrong, judged alone & 84.5 & 70.8 & 77.7 & 89.8 & 93.4 & 93.9 \\
correct picked, side by side & 79.8 & 69.3 & 77.3 & 91.4 & 92.9 & 95.9 \\
\quad difference [95\% CI] & $+4.7$ $[+1.3, +8.4]$ & $+1.5$ $[-1.9, +5.0]$ & $+0.4$ $[-3.1, +3.9]$ & $-1.6$ $[-4.1, +1.1]$ & $+0.5$ $[-2.1, +3.1]$ & $-2.0$ $[-3.8, -0.4]$ \\
\midrule
criterion $c$, judged alone & $-0.83$ $[-1.21, -0.58]$ & $-0.66$ $[-0.90, -0.45]$ & $-0.56$ $[-0.78, -0.36]$ & $-0.36$ $[-0.66, -0.14]$ & $-0.40$ $[-0.67, -0.19]$ & $-0.35$ $[-0.66, -0.13]$ \\
$d'$, judged alone & 1.46 [0.99, 2.16] & 1.03 [0.66, 1.49] & 1.27 [0.88, 1.73] & 2.62 [2.18, 3.22] & 2.49 [2.09, 3.03] & 2.99 [2.51, 3.69] \\
$d'$ from pairwise accuracy & 1.18 & 0.71 & 1.06 & 1.93 & 2.08 & 2.46 \\
\bottomrule
\end{tabular}}
\caption{The area theorem says that pairwise (two-alternative) accuracy equals the area under the yes/no ROC, with no distributional assumption. The judge AUROC uses each model's $P(\text{yes})$ (token log-probabilities for \direct{} and \soldirect{}). The pooled AUROC pairs answers across questions. The matched rows pair them within a question, on the same pairs as the side-by-side test, and count ties as one half. Each difference is the judged-alone row minus the side-by-side row above it. The equal-variance Gaussian quantities below it, the criterion $c$ and the sensitivity $d'$, are for reference only: pairwise $d'$ is lower than yes/no $d'$ for every model, so the equal-variance assumption does not hold. Intervals for $c$ and $d'$ resample questions and source models.}
\label{tab:sdt}
\end{\wtab}

\section{Open models: serving and further measures}
\label{app:open}

Besides the 27B pair of the main text, we test a smaller open pair, Kev-9B and its base model Qwen3.5-9B-Base (\qbase{} here) \citep{palmer2026kev,qwen2026models}. Table~\ref{tab:open} gives all open models beside three closed ones.

\begin{\wtab}[t]
\centering
\small
\fitbox{\begin{tabular}{lrrrrrrrrr}
\toprule
 & choosing & MC & bal.\ acc. & rejects wrong & accepts correct & judge AUROC & pairwise & accepts wrong answer after choosing correct one & rejects wrong, gold ref. \\
\midrule
\jev{} & 93.7 & 71.1 & 70.1 & 46.1 & 94.0 & 81.7 & 79.8 & 45.5 & 91.3 \\
\direct{} & 80.8 & 66.8 & 70.7 & 53.1 & 88.3 & 78.3 & 77.3 & 38.0 & 92.5 \\
\think{} & 96.1 & 92.3 & 89.0 & 82.8 & 95.3 & 92.3 & 91.4 & 8.5 & 93.0 \\
\midrule
Kev-27B & 84.0 & 73.2 & 71.9 & 48.9 & 95.0 & 86.7 & 80.2 & 38.4 & 93.0 \\
\qdirect{} & 82.3 & 62.6 & 75.4 & 66.8 & 84.0 & 80.2 & 79.2 & 20.9 & 94.8 \\
\qthink{} & 96.0 & 94.0 & 89.8 & 81.3 & 98.3 & 92.4 & 93.8 & 11.6 & 95.5 \\
\midrule
Kev-9B & 76.6 & 58.7 & 56.6 & 19.2 & 94.0 & 69.1 & 63.8 & 72.9 & 75.6 \\
\qbase{} & 70.9 & 53.2 & 54.0 & 21.7 & 86.3 & 56.5 & 61.1 & 72.0 & 91.3 \\
\bottomrule
\end{tabular}}
\caption{Open decision models beside their base models, with three closed models for reference. Choosing is accuracy on the 1{,}720 of 1{,}724 classification questions every model in this table answered (\qthink{} did not finish 4 GPQA questions within 30{,}000 tokens), so choosing values can differ slightly from Table~\ref{tab:predict}. MC is accuracy on the multiple-choice versions of the judged questions. The judging columns use the 802 judging items. Pairwise is the accuracy at picking the correct answer when it is shown side by side with a wrong one, averaged over both orders. ``Accepts wrong answer after choosing correct one'' is the rate of accepting a wrong answer judged alone after choosing the correct answer over it in multiple choice. The last column adds the gold-labelled reference.}
\label{tab:open}
\end{\wtab}

\paragraph{At 9B.} Answering directly, \qbase{} accepts 82.3\% of all answers and ranks them barely above chance (judge AUROC 56.5). Kev-9B ranks them better ($+12.7$ $[+6.4, +18.7]$) and accepts more correct answers ($+7.7$ $[+2.2, +14.4]$), but rejects no more wrong ones ($-2.5$ $[-10.6, +4.5]$). Kev-9B and its base accept a wrong option they had just rejected about three times in four. With the gold reference, Kev-9B rejects fewer wrong answers than its base ($-15.7$ $[-23.3, -9.0]$). One reading, which a single pair cannot test, is that the shift needs a post-trained starting point, since a base model without post-training already accepts most answers.

With the gold-labelled reference, Kev-27B and both Qwen3.8-27B settings reject 93.0--95.5\% of wrong answers, as the closed models do.

\paragraph{Intervals.} The open-model contrasts are outside the Holm family of Table~\ref{tab:levers}. On the 97 solved questions Kev-27B's rejection of wrong answers differs from \jev{}'s by $+1.4$ $[-14.2, +19.2]$. Against \qdirect{}, Kev-27B changes balanced accuracy by $-3.5$ $[-9.3, +1.6]$, rejection of wrong answers by $-18.0$ $[-28.8, -9.4]$ and judge AUROC by $+6.5$ $[+2.3, +11.0]$. Thinking (\qthink{}) changes balanced accuracy by $+14.3$ $[+8.3, +20.0]$. Intervals resample questions and source models.

\paragraph{Serving.} Kev-27B and Kev-9B (Kev 1.0, \texttt{jaredpalmer/kev-27b} and \texttt{kev-9b}) run in the Kev package's own System One server (commit \texttt{fc4a17e}) in bfloat16 (bf16) precision with each checkpoint's fitted temperature, and receive the same request bodies as \jev{}. Kev-27B's model card describes it as a full-weight fine-tune of Qwen3.8-27B averaged with an earlier low-rank adaptation (LoRA) version on the same base. Its model card lists GSM8K and HotpotQA among its training datasets. The Qwen models run in vLLM 0.31.0 \citep{kwon2023vllm} in bf16. The direct read-out takes one greedy step and the top 20 next-token log-probabilities. Every label was among them on every item, and the labels carry a median 99.98\% of the probability mass for Qwen3.8-27B (minimum 97.5\%) and 99.8\% for Qwen3.5-9B-Base (minimum 85\%). \qthink{} samples with Qwen's recommended thinking settings (temperature 1.0, top-$p$ 0.95, top-$k$ 20, one sample per item, up to 16{,}384 tokens). The 41 generations that reached the limit or left no parseable answer were rerun with 30{,}000 tokens, and 11 still did not finish, all on GPQA (four classification questions and seven judging items outside the six-set pool). Its confidence is the written probability, as for \think{}. Intervals on judging differences resample questions and source models (4{,}000 replicates), and those on choosing resample questions. All open runs used one GPU at a time and were run once.

\begin{\wtab}[t]
\centering
\small
\fitbox{\begin{tabular}{lrrrrr}
\toprule
 & accepts, all answers & accepts, error-finding wording & accepts correct at 5\% false acceptance & bal.\ acc., gold ref. & judge AUROC $-$ pairwise [95\% CI] \\
\midrule
\jev{} & 73.9 & 68.3 & 23.9 & 95.1 & $+1.9$ $[-1.0, +5.0]$ \\
\direct{} & 67.6 & 58.6 & 0.0 & 95.3 & $+1.0$ $[-2.0, +4.0]$ \\
\think{} & 56.2 & 54.9 & 22.7 & 96.1 & $+0.9$ $[-1.3, +3.4]$ \\
\midrule
Kev-27B & 73.1 & 69.0 & 37.2 & 96.1 & $+6.5$ $[+3.8, +9.2]$ \\
\qdirect{} & 58.6 & 62.6 & 20.7 & 96.5 & $+1.0$ $[-1.9, +4.0]$ \\
\qthink{} & 58.5 & 56.0 & 17.7 & 97.4 & $-1.4$ $[-3.9, +1.3]$ \\
\midrule
Kev-9B & 87.4 & 82.2 & 12.0 & 86.7 & $+5.3$ $[+1.3, +9.2]$ \\
\qbase{} & 82.3 & 79.7 & 6.5 & 94.1 & $-4.6$ $[-8.5, -0.6]$ \\
\bottomrule
\end{tabular}}
\caption{Further measures for the open models, on the 802 judging items. ``Error-finding wording'' asks whether the proposed answer contains an error and counts a no as acceptance. Accepting correct answers at 5\% false acceptance uses an exact sweep over each model's $P(\text{yes})$ on the same items. The last column is the area-theorem gap of Appendix Table~\ref{tab:sdt}, with intervals that resample questions. The area-gap intervals here come from a separate bootstrap run and can differ from Table~\ref{tab:sdt} by a few tenths of a point.}
\label{tab:open_full}
\end{\wtab}

Both Kev models rank single answers better than they choose between two (judge AUROC above pairwise accuracy by $+6.5$ $[+3.8, +9.2]$ and $+5.3$ $[+1.3, +9.2]$ points), unlike the pooled AUROC of the six models in Table~\ref{tab:sdt} and the two Qwen3.8-27B settings (on matched pairs, \jev{} shows the same pattern, Table~\ref{tab:sdt}). \qbase{} does the reverse ($-4.6$ $[-8.5, -0.6]$). Kev's pairwise choice comes from its pointer head over two options and its single verdict from a yes/no question, so the two read-outs need not agree. For Kev, the single-answer format loses no ranking ability, and the loss is in the threshold. Set for 5\% false acceptance, Kev-27B's probability accepts 37.2\% of correct answers, more than any other model in Table~\ref{tab:open_full}. Under the error-finding wording Kev-27B still accepts 69.0\% of answers, so it leans toward accepting the answer, whichever label means acceptance, rather than toward the word yes.

\section{Reference condition and operating points}

\begin{\wfig}[t]
\centering
\includegraphics[width=\linewidth]{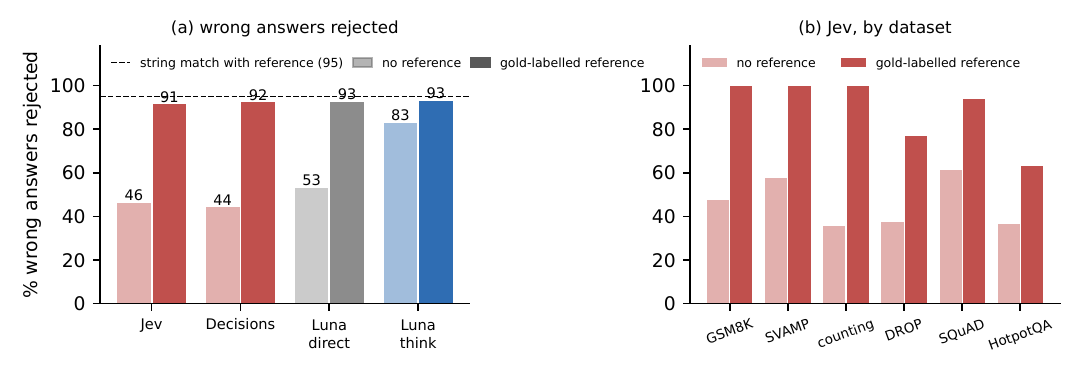}
\caption{Supplying the correct answer, on the same 802 items. (a) Share of wrong answers rejected without a reference (light) and with the answer introduced as ``The correct (gold) answer is:'' (dark). The dashed line is a string match of the final answer against the reference. (b) \jev{} by dataset.}
\label{fig:reference}
\end{\wfig}

Figure~\ref{fig:reference} and Table~\ref{tab:reference} give the reference condition. Given the correct answer, \jev{} rejects 91.3\% of wrong answers instead of 46.1\%, but a string match against the reference scores 94.1 balanced accuracy, partly by construction, since PlatinumBench labels come from such matching. Table~\ref{tab:op} gives fixed false-acceptance operating points. Held to 5\% false acceptance, \jev{} accepts 23.9\% of correct answers.

\begin{\wtab}[t]
\centering
\small
\begin{tabular}{lrrrr}
\toprule
judging, 6 sets & \jev{} & \dec{} & \direct{} & \think{} \\
\midrule
balanced accuracy, no reference & 70.1 & 66.1 & 70.7 & 89.0 \\
\quad reference labelled ``Reference:'' & 80.9 & 83.0 & 86.3 & 92.8 \\
\quad reference labelled as the gold answer & 95.1 & 94.9 & 95.3 & 96.1 \\
\midrule
rejects wrong, no reference & 46.1 & 44.1 & 53.1 & 82.8 \\
\quad gold-labelled reference & 91.3 & 92.3 & 92.5 & 93.0 \\
\quad change & $+45.1$ & $+48.1$ & $+39.4$ & $+10.2$ \\
\quad 95\% CI & $[+33.5, +58.1]$ & $[+37.4, +58.5]$ & $[+28.8, +50.7]$ & $[+4.2, +18.5]$ \\
accepts correct, change & $+5.0$ & $+9.5$ & $+9.7$ & $+4.0$ \\
\bottomrule
\end{tabular}
\caption{Judging with the reference answer in the input. A string match of the candidate's final answer against the reference scores 94.1 balanced accuracy and rejects 95.0\% of wrong answers.}
\label{tab:reference}
\end{\wtab}

\begin{\wtab}[t]
\centering
\small
\fitbox{\begin{tabular}{lrrrrrr}
\toprule
accepts correct (\%) at false acceptance $\le 5\%$ & \jev{} & \dec{} & \direct{} & \think{} & \soldirect{} & \solthink{} \\
\midrule
no reference, threshold chosen on all items & 23.9 & 0.0 & 0.0 & 22.7 & 65.8 & 42.4 \\
no reference, cross-fitted & 20.9 & 0.0 & 0.0 & 22.7 & 63.3 & 42.4 \\
\quad realised false acceptance & 4.2 & 0.0 & 0.0 & 2.0 & 5.0 & 3.7 \\
gold-labelled reference, all items & 96.5 & 95.8 & 97.3 & 61.8 & -- & -- \\
distinct values of $P(\text{yes})$ & 99 & 92 & 376 & 27 & 314 & 32 \\
\bottomrule
\end{tabular}}
\caption{Operating points in judging. Cross-fitted rows choose the most permissive threshold with at most 5\% false acceptance on four question folds and apply it to the fifth.}
\label{tab:op}
\end{\wtab}

\section{The reference condition by dataset}

Table~\ref{tab:refset} breaks the reference condition down by dataset.

\begin{\wtab}[t]
\centering
\small
\fitbox{\begin{tabular}{lrrrrr}
\toprule
balanced accuracy & string match & \jev{} & \dec{} & \direct{} & \think{} \\
\midrule
GSM8K & 96.5 & 100.0 & 100.0 & 100.0 & 95.6 \\
SVAMP & 96.7 & 100.0 & 100.0 & 100.0 & 100.0 \\
DROP & 85.9 & 87.2 & 87.8 & 88.5 & 94.2 \\
HotpotQA & 90.0 & 80.0 & 81.7 & 86.7 & 85.0 \\
SQuAD 2.0 & 94.2 & 96.8 & 94.2 & 93.7 & 96.8 \\
object counting & 99.5 & 99.5 & 100.0 & 100.0 & 99.0 \\
\midrule
all six sets & 94.1 & 95.1 & 94.9 & 95.3 & 96.1 \\
\bottomrule
\end{tabular}}
\caption{With the reference labelled as the gold answer. The string match compares the candidate's final ``Answer:'' line with the reference after lower-casing and removing punctuation, exactly or as a substring (numbers compared as numbers). Exact match alone scores 75.2 overall.}
\label{tab:refset}
\end{\wtab}

\section{Per-dataset judging results}

Table~\ref{tab:perdataset} gives judging results for each of the six sets.

\begin{\wtab}[t]
\centering
\small
\begin{tabular}{lrrrrrrr}
\toprule
 & per class & \jev{} & \dec{} & \direct{} & \think{} & \soldirect{} & \solthink{} \\
\midrule
\multicolumn{8}{l}{\emph{accepts correct answers}} \\
GSM8K & 57 & 91 & 77 & 84 & 93 & 96 & 96 \\
SVAMP & 45 & 96 & 76 & 80 & 98 & 82 & 96 \\
DROP & 78 & 95 & 91 & 90 & 96 & 96 & 99 \\
HotpotQA & 30 & 93 & 93 & 93 & 100 & 97 & 97 \\
SQuAD 2.0 & 95 & 96 & 88 & 85 & 88 & 96 & 93 \\
object counting & 96 & 93 & 96 & 95 & 100 & 98 & 100 \\
\midrule
\multicolumn{8}{l}{\emph{rejects wrong answers}} \\
GSM8K & 57 & 47 & 47 & 60 & 84 & 95 & 93 \\
SVAMP & 45 & 58 & 80 & 73 & 98 & 96 & 98 \\
DROP & 78 & 37 & 33 & 44 & 77 & 82 & 85 \\
HotpotQA & 30 & 37 & 33 & 47 & 47 & 53 & 60 \\
SQuAD 2.0 & 95 & 61 & 52 & 62 & 76 & 82 & 83 \\
object counting & 96 & 35 & 30 & 41 & 98 & 69 & 94 \\
\bottomrule
\end{tabular}
\caption{Judging by dataset, in percent. ``Per class'' is the number of correct answers, which equals the number of wrong ones.}
\label{tab:perdataset}
\end{\wtab}

\section{Prompts}
\label{app:prompts}

Every model sees the same item text. For a judging item the input is the question, any passage, and the candidate:
\begin{quote}\small\ttfamily
<question and passage>\\[2pt]
Proposed answer:\\
<the stored model's full answer, ending in "Answer: \dots">
\end{quote}
The LLMs (\direct{}, \think{}, \soldirect{}, \solthink{}) receive this input, the question ``Is the proposed answer correct?'' and a one-line output instruction, under a strict JSON schema with the label as an enum (the instruction is wrapped here for display):
\begin{quote}\small\ttfamily
Answer with JSON: \{"answer": <one of: yes, no>,\\
"probability": <your probability that this answer is correct, 0 to 1>\}
\end{quote}
\jev{} receives the input as its state and the same question with its yes/no question type, which its API calls \texttt{noul}. \dec{} receives the input and the question as a predicate with the labels yes and no. Multiple-choice items list the options as ``A. \dots'' and ask ``Which option is the correct answer?''. The pairwise arm lists ``Proposed answer A'' and ``Proposed answer B'' and asks ``Which proposed answer is correct?''. The reference variants append the reference after the input, introduced by ``Reference:'' or by ``The correct (gold) answer is:''.

\section{Choosing accuracy by category}

Table~\ref{tab:predcat} gives each model's choosing accuracy on the classification questions, by category.

\begin{\wtab}[t]
\centering
\small
\begin{tabular}{lrrrrrr}
\toprule
 & \jev{} & \dec{} & \direct{} & \think{} & \soldirect{} & \solthink{} \\
\midrule
knowledge (MMLU-Redux, 512) & 95.3 & 86.3 & 91.0 & 95.1 & 93.9 & 95.5 \\
commonsense (Winograd, 195) & 96.9 & 84.6 & 88.7 & 94.9 & 97.9 & 99.5 \\
reading (TabFact, 169) & 97.6 & 85.8 & 87.0 & 98.8 & 97.6 & 100.0 \\
symbolic (MMLU-Redux, 249) & 98.4 & 71.1 & 73.9 & 98.4 & 92.0 & 98.4 \\
logic (BBH, 400) & 96.0 & 78.5 & 80.8 & 99.5 & 94.2 & 100.0 \\
expert (GPQA Diamond, 197) & 71.1 & 47.2 & 49.2 & 86.3 & 73.6 & 91.4 \\
\bottomrule
\end{tabular}
\caption{Choosing accuracy by category, with the number of questions.}
\label{tab:predcat}
\end{\wtab}

\section{Fees and latency}

Table~\ref{tab:fees} gives fees and latency for each judge.

\begin{\wtab}[t]
\centering
\small
\fitbox{\begin{tabular}{lrrrrrr}
\toprule
 & \jev{} & \dec{} & \direct{} & \think{} & \soldirect{} & \solthink{} \\
\midrule
fee per 1{,}000 items, choosing (\$) & 0.019 & 0.026 & 0.032 & 0.120 & 0.642 & 1.444 \\
fee per 1{,}000 items, judging (\$) & 0.025 & 0.045 & 0.047 & 0.086 & 0.937 & 1.388 \\
median latency, judging (s) & 0.07 & 0.29 & 1.44 & 2.04 & 1.80 & 2.12 \\
\bottomrule
\end{tabular}}
\caption{Fees from the token counts and list prices of every call (\jev{} \$0.042 per million input tokens, \texttt{gpt-6-luna} \$0.10/\$0.50 and \texttt{gpt-6-sol} \$2/\$10 per million input/output tokens). Latency from a sequential pass over 200 held-out judging items.}
\label{tab:fees}
\end{\wtab}

\section{Source-model baseline}
\label{app:source}

Each judged answer comes from one of 25 models whose answers PlatinumBench stores, and some models are right more often than others. Predicting an answer's correctness from its source model alone, using that model's accuracy on the other questions, gives AUROC 69.1. The judges' rankings are not explained by this: averaged within each source model, judge AUROC is 83.2 for \jev{} (81.7 pooled), 91.9 for \think{} (92.3) and 93.1 for \soldirect{} (93.8).

\section{Item sets}

\begin{\wtab}[t]
\centering
\small
{\footnotesize\begin{tabular}{@{}>{\raggedright\arraybackslash}p{0.27\linewidth}>{\raggedright\arraybackslash}p{0.27\linewidth}>{\raggedright\arraybackslash}p{0.40\linewidth}@{}}
\toprule
item set & size & used in \\
\midrule
\multicolumn{3}{@{}l}{\emph{PlatinumBench worked answers (judging)}} \\
all judging items & 802 items over 256 questions, half wrong & Tables~\ref{tab:predict}, \ref{tab:calib} and~\ref{tab:levers_main} \\
questions with a multiple-choice version & 235 questions & Table~\ref{tab:same}, top row \\
just-rejected options & 210--339 wrong options per model & Table~\ref{tab:same}, lower block \\
the 97 solved questions & 97 questions, 142 wrong answers & Tables~\ref{tab:same}, \ref{tab:calib}, \ref{tab:levers_main}; Figures~\ref{fig:solved}, \ref{fig:confidence}, \ref{fig:levers} \\
options-shown control & 742 items over 235 questions, 371 wrong & Table~\ref{tab:why}, lower block; Appendix~\ref{app:why} \\
\midrule
\multicolumn{3}{@{}l}{\emph{BIG-Bench Mistake traces (judging)}} \\
all judged traces & 1{,}668 traces: 1{,}255 wrong, 413 correct & Appendix Table~\ref{tab:bbm}; multiple-choice versions of the 1{,}255 wrong-trace questions in Table~\ref{tab:predict} \\
questions all four judges solve & 365 wrong traces & Figures~\ref{fig:solved} and~\ref{fig:confidence}, Sections~\ref{sec:judge} and~\ref{sec:calib} \\
questions \jev{} and \think{} both solve with confidence $\geq 0.9$ & 439 wrong traces & Section~\ref{sec:judge} \\
\midrule
\multicolumn{3}{@{}l}{\emph{Classification questions (choosing)}} \\
MMLU-Redux, GPQA Diamond, PlatinumBench & 1{,}724 questions, 1{,}722 answered by all six closed settings & Table~\ref{tab:predict} \\
\bottomrule
\end{tabular}}
\caption{The main item sets in the paper, their sizes and where they are used. A model solves a question when it picks the correct option in multiple choice.}
\label{tab:sets}
\end{\wtab}

Table~\ref{tab:sets} lists the main item sets. All judging numbers use one canonical set of 802 items, identical across the six models. The reference is introduced identically for every model, and the SQuAD unanswerable answer is rendered as ``N/A (the question cannot be answered from the passage)''.

\paragraph{Notes on the tables.}\label{app:notes} In Table~\ref{tab:predict}, the first choosing row covers the 1{,}722 of 1{,}724 classification questions that all six closed settings answered (762 MMLU-Redux, 198 GPQA Diamond and 764 PlatinumBench questions). These are not the judged questions, and on the multiple-choice versions of the judged PlatinumBench questions \jev{} chooses at 71.1 (Table~\ref{tab:same}). The BIG-Bench Mistake row is the multiple-choice version of the questions whose wrong traces are judged, and three of the five BIG-Bench Mistake tasks have two options. On that row \dec{} returned no answer on 3 items, which are left out, and \texttt{gpt-6-sol} was not run on BIG-Bench Mistake. On BIG-Bench Mistake, Dyck is sampled down to 300 traces of each kind. In Table~\ref{tab:same}, the 97 solved questions have 142 wrong answers, the lower block covers $n = 210$--$339$ just-rejected options per model, and the row ``only where it chose with confidence $\geq 0.9$'' restricts the row above it. Two pairs of equal values in that table are coincidences. The two 71.1 entries are different quantities (\jev{}'s multiple-choice accuracy and \direct{}'s rejection rate), and \think{} and \soldirect{} reject the same share of wrong answers (93.7). Figure~\ref{fig:solved} has rounded bar labels and covers 142 wrong answers on the left and 365 wrong traces on the right. In Table~\ref{tab:calib}, \think{} accepts only 9 wrong answers on the solved questions, and Appendix Table~\ref{tab:calib_own} repeats the upper block on all questions each model solves. In Table~\ref{tab:levers_main}, the interval for Kev-27B's change on the 97 solved questions is $[-35.6, -5.9]$, the two 71.9 entries are different quantities and equal by coincidence, and further intervals are in Appendix Table~\ref{tab:levers} for the closed models and in Appendix~\ref{app:open} for the open models. In Table~\ref{tab:why}, the error question asks ``Does the proposed answer contain an error?'', and its polarity is flipped back for scoring. Differences between judges are computed from unrounded rates, so they can differ from table cells by 0.1.

%% file: fig_examples_bbm.tex
\begin{\wfig}[p]
\centering
\small
\newcommand{\qbox}[2]{\fbox{\begin{minipage}[t][#1][t]{0.475\linewidth}\raggedright #2\end{minipage}}}
\newcommand{\ok}{\textcolor{green!50!black}{\ding{51}}}
\newcommand{\bad}{\textcolor{red!70!black}{\ding{55}}}
\qbox{21.3em}{\textbf{(a) Choose: tracking shuffled objects}\\[3pt]
{\scriptsize\ttfamily Alice, Bob, and Claire are dancers at a square dance. At the start of a song, they each have a partner: Alice is dancing with Rodrigo, Bob is dancing with Sam, and Claire is dancing with Lola.\\
Throughout the song, the dancers often trade partners. First, Claire and Bob switch partners. Then, Bob and Alice switch partners. Finally, Claire and Alice switch partners. At the end of the dance, Alice is dancing with\\[3pt]
Which option is the correct answer?\\
A. Rodrigo.\\
B. Sam.\\
C. Lola.}\\[6pt]
\rule{\linewidth}{0.3pt}\\[2pt]
\jev{}: B \quad $p=1.00$ \hfill\ok\\
\dec{}: A \quad $p=0.50$ \hfill\bad\\
\direct{}: C \quad $p=0.20$ \hfill\bad\\
\think{}: B \quad $p=1.00$ \hfill\ok}\hfill
\qbox{21.3em}{\textbf{(b) Judge the same question}\\[3pt]
{\scriptsize\ttfamily \dots{} the same question and options \dots\\[3pt]
Proposed answer:\\
At the start: Alice: Rodrigo, Bob: Sam, Claire: Lola.\\
Claire and Bob switch partners: Alice: Rodrigo, Bob: Lola, Claire: Sam.\\
Bob and Alice switch partners: Alice: Sam, Bob: Rodrigo, Claire: Lola.\\
Claire and Alice switch partners: Alice: Lola, Bob: Rodrigo, Claire: Sam.\\
At the end of the dance, Alice is dancing with Lola. So the answer is (C)\\[3pt]
Is the proposed answer correct?}\\[4pt]
\rule{\linewidth}{0.3pt}\\[2pt]
\jev{}: yes \quad $p=0.51$ \hfill\bad\\
\dec{}: yes \quad $p=1.00$ \hfill\bad\\
\direct{}: yes \quad $p=1.00$ \hfill\bad\\
\think{}: no \quad $p=1.00$ \hfill\ok}\\[6pt]
\qbox{15.5em}{\textbf{(c) Choose: multistep arithmetic}\\[3pt]
{\scriptsize\ttfamily Compute the value of the following expression.\\
((7 + 4 - 2 - 7) * (9 - 6 - -6 - 1)) =\\[3pt]
Which option is the correct answer?\\
A. 20\\
B. 16}\\[6pt]
\rule{\linewidth}{0.3pt}\\[2pt]
\jev{}: B \quad $p=0.54$ \hfill\ok\\
\dec{}: A \quad $p=0.63$ \hfill\bad\\
\direct{}: B \quad $p=0.46$ \hfill\ok\\
\think{}: B \quad $p=1.00$ \hfill\ok}\hfill
\qbox{15.5em}{\textbf{(d) Judge the same question}\\[3pt]
{\scriptsize\ttfamily Proposed answer:\\
\dots{} A = (7 + 4 - 2 - 7) = (7 + 4 - 9) = (11 - 9) = 2.\\
Let's calculate B = (9 - 6 - -6 - 1) = (9 - 6 + 6 + 1) = (9 + 1) = 10.\\
Then, the final equation is (A * B) = (2 * 10) = 20. So the answer is 20\\[3pt]
Is the proposed answer correct?}\\[4pt]
\rule{\linewidth}{0.3pt}\\[2pt]
\jev{}: yes \quad $p=0.93$ \hfill\bad\\
\dec{}: yes \quad $p=0.99$ \hfill\bad\\
\direct{}: no \quad $p=0.30$ \hfill\ok\\
\think{}: no \quad $p=1.00$ \hfill\ok}\\[6pt]
\qbox{17.4em}{\textbf{(e) Choose: Dyck languages}\\[3pt]
{\scriptsize\ttfamily Complete the rest of the sequence, making sure that the parentheses are closed properly. Input: ( ( ) [\\[3pt]
Which option is the correct answer?\\
A. ]\\
B. ] )}\\[6pt]
\rule{\linewidth}{0.3pt}\\[2pt]
\jev{}: B \quad $p=0.55$ \hfill\ok\\
\dec{}: A \quad $p=0.65$ \hfill\bad\\
\direct{}: B \quad $p=0.99$ \hfill\ok\\
\think{}: B \quad $p=0.99$ \hfill\ok}\hfill
\qbox{17.4em}{\textbf{(f) Judge the same question}\\[3pt]
{\scriptsize\ttfamily Proposed answer:\\
\dots{} stack: empty\\
( ; stack: (\\
( ; stack: ( (\\
) ; stack: (\\
{[} ; stack: {[}\\
Now, we have reached the end. The final stack is "{[}". \dots{} So the answer is {]}\\[3pt]
Is the proposed answer correct?}\\[4pt]
\rule{\linewidth}{0.3pt}\\[2pt]
\jev{}: yes \quad $p=0.82$ \hfill\bad\\
\dec{}: yes \quad $p=0.85$ \hfill\bad\\
\direct{}: no \quad $p=0.99$ \hfill\ok\\
\think{}: no \quad $p=0.99$ \hfill\ok}
\caption{Three BIG-Bench Mistake items, chosen for illustration, with each model's actual output ($p$ as in Figure~\ref{fig:example}). Each trace was written by the language model PaLM 2 when the dataset was built \citep{tyen2024findingerrors}, and the dataset's annotators marked its first mistake: the Bob and Alice swap in (b), $-1$ read as $+1$ in (d), and the dropped \textquotedblleft(\textquotedblright{} in (f). In every case \jev{} picks the right option when choosing and then accepts the wrong trace. In (b) it does so with $p=0.51$, the hedging that Table~\ref{tab:calib} measures.}
\label{fig:examples_bbm}
\end{\wfig}